\documentclass[letterpaper,journal]{IEEEtran}
\usepackage{amsmath,amsfonts}
\usepackage{algorithmic}
\usepackage{algorithm}
\usepackage{array}
\usepackage{booktabs}
\usepackage[caption=false,font=normalsize,labelfont=sf,textfont=sf]{subfig}
\usepackage{textcomp}
\usepackage{stfloats}
\usepackage{url}
\usepackage{verbatim}
\usepackage{graphicx}
\usepackage[nocompress]{cite}
\usepackage[table]{xcolor}
\usepackage{xspace}
\usepackage{capt-of}
\usepackage{etoolbox}
\usepackage{hyperref}
\hypersetup{colorlinks=true}

\newcommand{\name}{WorldVerse\xspace}
\definecolor{cvprblue}{rgb}{0.21,0.49,0.74}
\definecolor{scoreBest}{HTML}{FEDECD}
\definecolor{scoreSecond}{HTML}{dfeafd}
\DeclareRobustCommand{\bestscore}[1]{\colorbox{scoreBest}{#1}}
\DeclareRobustCommand{\secondscore}[1]{\colorbox{scoreSecond}{#1}}

\newcommand{\insertfig}{%
    \setcounter{figure}{0}%
    \vspace{-1mm}
    {\large\url{https://world-verse.github.io}\par}
    \vspace{2mm}
    \includegraphics[width=0.95\linewidth]{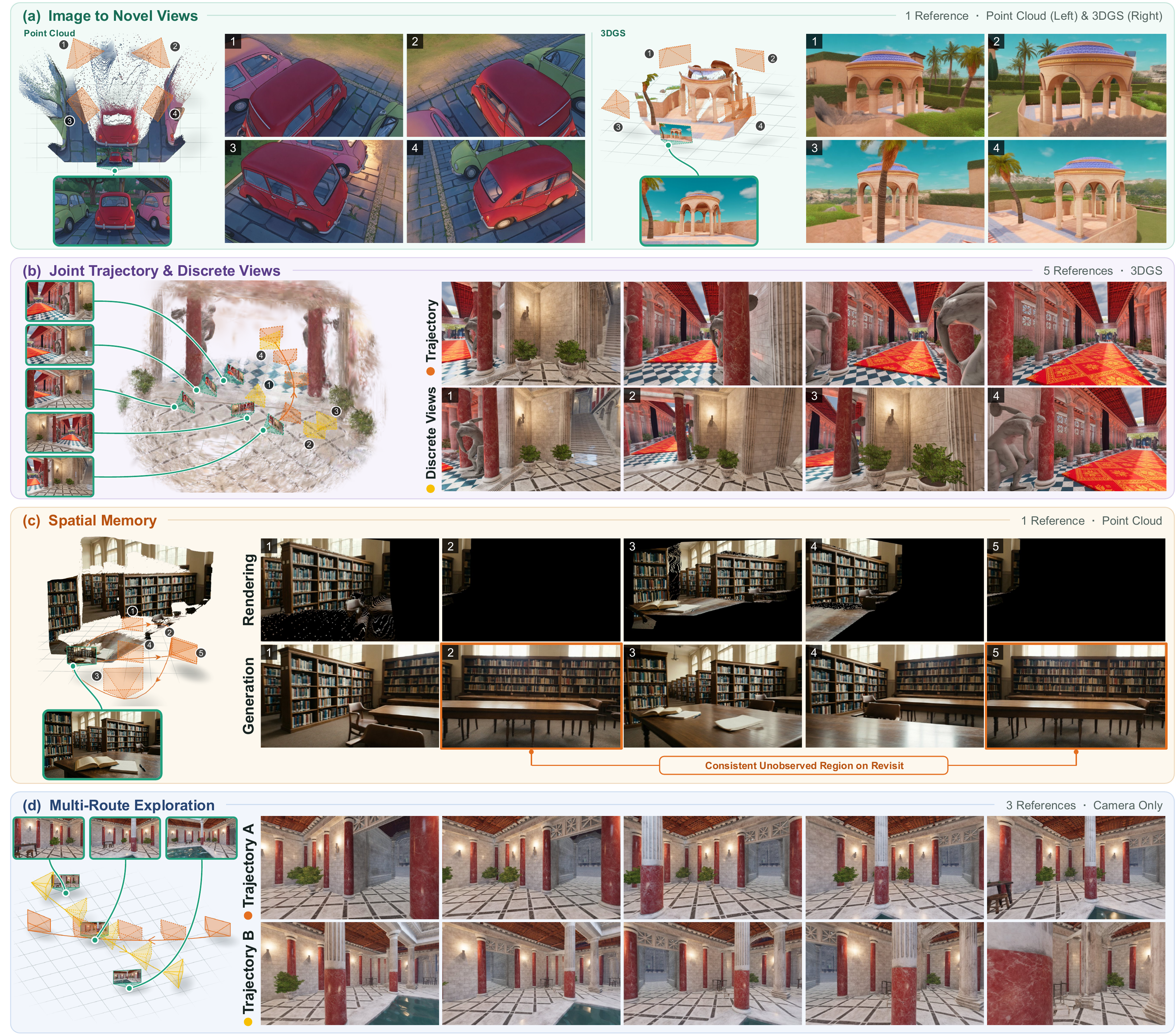}
    \vspace{-3mm}
    \captionof{figure}{
        \textbf{Versatile world generation with \name.}
        \name unifies precise camera control, flexible view organization, and consistent cross-view synthesis across freely composed view layouts:
        \textbf{(a)}~single-image novel view synthesis with point-cloud or 3DGS priors,
        \textbf{(b)}~joint trajectory and discrete-view synthesis in one pass,
        \textbf{(c)}~revisit spatial memory across largely unobserved regions, and
        \textbf{(d)}~camera-only multi-route exploration.
    }
    \label{fig:teaser}
    \vspace{-9mm}
}

\makeatletter
\apptocmd{\@maketitle}{\centering \insertfig}{}{}
\makeatother

\begin{document}

\title{\name: Any Views To Compose,\\One World To Traverse}

\author{Yuxue~Yang\textsuperscript{*}, Chenjie~Cao\textsuperscript{*\ \S}, Yisu~Zhang, Xuhui~Zuo, Yuyang~Yin, Junta~Wu,\\
Lue~Fan\textsuperscript{\textdagger}, Chunchao~Guo\textsuperscript{\textdagger},
Tengfei~Wang\textsuperscript{\textdagger}, Zhaoxiang~Zhang\textsuperscript{\textdagger}%
\thanks{\textbullet\enspace Yuxue~Yang and Zhaoxiang~Zhang are with School of Artificial Intelligence, University of Chinese Academy of Sciences, Beijing 100049, China.}%
\thanks{\textbullet\enspace Yuxue~Yang, Lue~Fan, and Zhaoxiang~Zhang are with Institute of Automation, Chinese Academy of Sciences, Beijing 100190, China. E-mail: \mbox{\{yangyuxue2023, lue.fan, zhaoxiang.zhang\}@ia.ac.cn}.}%
\thanks{\textbullet\enspace Chenjie~Cao, Yisu~Zhang, Xuhui~Zuo, Yuyang~Yin, Junta~Wu, \mbox{Chunchao~Guo}, and Tengfei~Wang are with Tencent~Hunyuan, Shenzhen 518054, China. E-mail: \mbox{\{chunchaoguo, tengfeiwang12\}@gmail.com}.}%
\thanks{\textbullet\enspace *\enspace Equal contribution.\enspace \S\enspace Project lead.\enspace \textdagger\enspace Corresponding authors.}%
}

\markboth{}%
{\name}

\maketitle

\begin{abstract}
Generative world modeling transforms limited observations into a coherent 3D world for traversal across sparse views, continuous trajectories, and multiple routes.
View-based models synthesize separated views without guaranteeing trajectory smoothness, whereas trajectory-based video models waste computation on transition frames and weaken consistency across routes and revisits.
We introduce \textbf{\name}, a versatile video-diffusion world model unifying precise camera control, flexible view organization, and consistent cross-view synthesis through three designs.
First, frame-wise VAE latents and bidirectional joint attention decouple views from sequential clips to compose discrete, continuous, and hybrid layouts in one pass.
Second, Rank-Based Rotary Positional Encoding (RankRoPE) replaces frame indices with pose ranks for trajectory smoothness, permutation invariance, and spatial memory across revisits.
Third, unified 3D rendering guidance injects point-cloud or 3D Gaussian Splatting (3DGS) priors alongside Pl\"ucker rays and camera-only training to preserve generative priors across unobserved and corrupted regions.
We further adapt \name into a 4-step autoregressive variant for streaming, long-horizon exploration.
Experiments show that \name excels in single-image exploration with precise camera control and spatial memory, sparse-view novel view synthesis, and 3DGS enhancement.
\end{abstract}


\section{Introduction}
\IEEEPARstart{G}{enerative} world modeling aims to transform limited visual observations into a coherent, high-fidelity 3D world that users and agents can traverse on demand.
Applications such as novel view synthesis, sparse-view 3D reconstruction, rendering enhancement, and open-ended exploration all require observations at specified camera poses, yet organize those views differently.
Novel view synthesis and rendering enhancement often need only sparse, widely separated views, whereas exploration requires continuous observations along camera trajectories.
Open-ended exploration further demands coherent observations across multiple routes spanning different scene regions, including revisits to previously observed or synthesized locations.
Meeting these diverse demands requires a generative world model that unifies \textbf{precise camera control}, \textbf{flexible view organization}, and \textbf{consistent cross-view synthesis} across discrete views, multiple routes, and revisits.

However, existing methods satisfy these requirements only partially by structuring generation around either an unordered view set or a single ordered camera trajectory.
View-based methods~\cite{seva,framecrafter,anyrecon} generate images at specified poses via shared scene representations or joint multi-view modeling.
This allows flexible view organization, yet does not guarantee temporal smoothness along continuous trajectories.
Trajectory-based methods~\cite{gen3c,trajectorycrafter,neoverse,lyra2,artifixer,fixanything}, in contrast, inherit strong spatiotemporal priors from pretrained video diffusion models~\cite{hunyuanvideo,ltx,cogvideox,wan} for smooth trajectories, yet waste computation on unneeded transition frames for sparse views.
Moreover, generating segments separately or indexing by frame order weakens consistency across routes and revisits.
The core challenge is to reconcile arbitrary view composition with coherent, pose-accurate generation in one model.

To this end, we introduce \textbf{\name}, a versatile generative world model supporting freely composed view layouts and diverse 3D priors, enabling users and agents to traverse one coherent 3D world under precise camera control and revisit it with persistent spatial memory, as illustrated in Fig.~\ref{fig:teaser}.
Built on a pretrained video diffusion backbone~\cite{wan}, \name achieves temporal smoothness along continuous trajectories and cross-view consistency across discrete views, multiple routes, and revisits through three complementary designs.
First, we remove temporal compression from the video VAE so each view forms an independent frame-wise latent, and process clean reference and noisy target latents via bidirectional joint attention.
This decouples individual views from sequential clips, enabling discrete views, continuous trajectories, or hybrid layouts in a single pass, as shown in Fig.~\ref{fig:teaser}(a) and (b).
Second, we introduce Rank-Based Rotary Positional Encoding (\textbf{RankRoPE}) to organize cross-view attention by 3D camera poses rather than frame indices.
By replacing frame indices in native 3D RoPE~\cite{roformer} with pose ranks via cyclic frequency allocation, neighboring poses receive small relative phase offsets that preserve trajectory smoothness.
Meanwhile, generation remains permutation-invariant to the input view order, and revisited views can sustain spatial memory even across largely unobserved regions, as shown in Fig.~\ref{fig:teaser}(c).
Third, we combine \textbf{unified 3D rendering guidance} with \textbf{dedicated camera-only training}.
From reference images, off-the-shelf 3D reconstruction recovers camera poses and explicit 3D priors, such as point clouds~\cite{colmap,vggtomega} or 3D Gaussian Splatting (3DGS)~\cite{gaussian_splatting,splatanything}.
\name unifies these 3D priors under a single 3DGS rendering representation and injects target-view renderings through a lightweight control branch to align generation with observed geometry.
Since sparse-view reconstructions inevitably leave large holes and artifacts, we condition all reference and target tokens on per-pixel Pl\"ucker rays and dedicate a substantial portion of training to the \emph{camera-only} setting with zeroed rendering inputs.
This preserves the pretrained video prior so \name faithfully follows target cameras to complete missing or corrupted regions, and even remains controllable without 3D renderings, as illustrated in Fig.~\ref{fig:teaser}(d).

Trained across variable resolutions, aspect ratios, and view counts, \name leverages these designs to synthesize arbitrary target-view layouts in one pass from single images, unordered image sets, or videos under flexible inference configurations.
For interactive, long-horizon exploration, we further adapt bidirectional \name into a 4-step autoregressive variant (\name{}-AR) via windowed AR fine-tuning and two-stage distillation for streaming generation.
At inference, \name{}-AR can also condition on globally consistent anchor views pre-generated by bidirectional \name, combining global coverage with incremental synthesis to mitigate drift over extended exploration.

Extensive experiments in Sec.~\ref{sec:experiments} validate these capabilities across diverse benchmarks, demonstrating strong performance on single-image world exploration with precise camera control and persistent spatial memory, sparse-view novel view synthesis, and sparse-view 3DGS enhancement.

Our main contributions are summarized as follows:
\begin{itemize}[\setlength{\topsep}{1pt}]
    \item We present \textbf{\name}, a versatile model with frame-wise latents, bidirectional joint attention, and \textbf{RankRoPE} for permutation-invariant, consistent synthesis across discrete views, trajectories, routes, and revisits in one pass.
    \item We integrate unified 3D rendering guidance for point clouds and 3DGS with Pl\"ucker rays and camera-only training, guiding geometry while preserving generative priors across unobserved and corrupted regions.
    \item We adapt bidirectional \name into a 4-step autoregressive variant for interactive, long-horizon exploration, demonstrating versatility across traversal, sparse-view novel view synthesis, and 3DGS enhancement.
\end{itemize}

\section{Related Work}
\label{sec:related_work}
Prior work on generative world modeling and view synthesis can be organized along two orthogonal axes.
For view composition, existing methods divide into view-based and trajectory-based paradigms; for camera control, they rely on implicit conditioning or explicit 3D guidance.
Below, we briefly review and compare related work across these four aspects.

\subsection{View-Based Generation}
\label{sec:rw_view_based}
View-based methods synthesize arbitrarily composed target views without being restricted to continuous video sequences, encompassing feed-forward latent-geometry models~\cite{rayzer,lagernvs} and multi-view diffusion models~\cite{seva,mvgenmaster,edit,inspatioworldfm,4dgen,framecrafter,anyrecon}.
Recent works such as SEVA~\cite{seva} adapt image diffusion models into multi-view diffusion models to achieve consistent cross-view generation.
Most closely related to our work, FrameCrafter~\cite{framecrafter} starts from a video diffusion model and unlocks arbitrary target-view organization by setting all temporal frame indices in 3D RoPE to zero.
However, collapsing temporal indices discards relative proximity cues among views and degrades smoothness along continuous trajectories.
In contrast, \name replaces 3D RoPE frame indices with camera-pose ranks, achieving permutation invariance while injecting relative 3D spatial relationships into attention.

\subsection{Trajectory-Based Generation}
\label{sec:rw_trajectory_based}
With the rapid progress of large-scale video diffusion models~\cite{hunyuanvideo,ltx,cogvideox,wan}, trajectory-based methods leverage their rich spatiotemporal priors for camera-controlled generation along continuous paths~\cite{gen3c,lyra2,neoverse,fantasyworld,inspatio,stateflow,stereoworld,diffusion4d,worldcrafter,wonder,matrix3d,roge}.
Representative models such as Gen3C~\cite{gen3c}, Lyra~2.0~\cite{lyra2}, and NeoVerse~\cite{neoverse} follow target camera trajectories to produce high-fidelity views with strong coherence.
However, temporal VAE compression restricts each generation pass to a single continuous clip, wasting computation on unneeded transition frames for sparse views;
meanwhile, sequential frame indexing in 3D RoPE assigns distant indices to revisited views at the same pose, causing inconsistent appearance upon return.
To address both limitations, \name decouples individual views via frame-wise latents and injects camera-pose ranks into RoPE, preserving permutation invariance while encoding relative 3D spatial relationships in attention to compose discrete views, continuous trajectories, and hybrid layouts in one pass.

\subsection{Implicit Camera Conditioning}
\label{sec:rw_implicit_camera}
To synthesize observations at specified target camera poses, implicit camera conditioning injects camera parameters directly into the generative model.
Direct approaches encode extrinsic camera matrices or pose vectors into embeddings injected into network features or attention tokens~\cite{motionctrl,recammaster,wonderland}.
For finer spatial alignment, subsequent methods represent each view as a per-pixel Pl\"ucker ray map and project these ray embeddings into diffusion blocks~\cite{cameractrl,seva,lyra2,panoworld}.
Another line of work integrates camera geometry directly into positional encodings, including projective relative encodings in PRoPE~\cite{prope} and its auxiliary-branch world-model extensions~\cite{worldplay,dreamxworld,matrixgame35}, relative pose injection in ReRoPE~\cite{rerope}, and sightline-coordinate encoding in SCoPE~\cite{scope}.
\name combines per-pixel Pl\"ucker ray conditioning for precise camera control with RankRoPE, injecting 3D spatial relationships among views into attention to enhance cross-view consistency.

\subsection{Explicit 3D Rendering Guidance}
\label{sec:rw_explicit_3d}
Whereas implicit conditioning relies on large-scale training to infer perspective transformations purely from learned attention over camera parameters, explicit guidance first reconstructs a 3D prior from reference observations~\cite{colmap,vggtomega,splatanything,gaussian_splatting} and projects it onto target cameras via deterministic projection equations to supply reliable geometric cues.
By conditioning video diffusion on target-view renderings of point clouds~\cite{viewcrafter,gen3c,trajectorycrafter,voyager,worldstereo,worldexpand} or 3D Gaussian Splatting (3DGS)~\cite{uni3c,neoverse,lyra2,difix,genfusion,gsfixer,artifixer,artifactworld,fixanything}, models such as Gen3C~\cite{gen3c}, NeoVerse~\cite{neoverse}, and ArtiFixer~\cite{artifixer} achieve tighter geometric alignment across novel viewpoints.
However, existing approaches are typically restricted to a single 3D representation and rely heavily on rendered pixels, struggling to maintain controllable generation and spatial memory across unobserved regions where 3D coverage is missing.
\name unifies point clouds and 3DGS under a single 3DGS rendering interface in a lightweight control branch, while dedicating a substantial portion of training to the camera-only setting so one model rectifies corrupted renderings and hallucinates persistent content even across regions lacking 3D priors.

\section{Method}
\label{sec:method}

\begin{figure*}[!t]
    \centering
    \includegraphics[width=\textwidth]{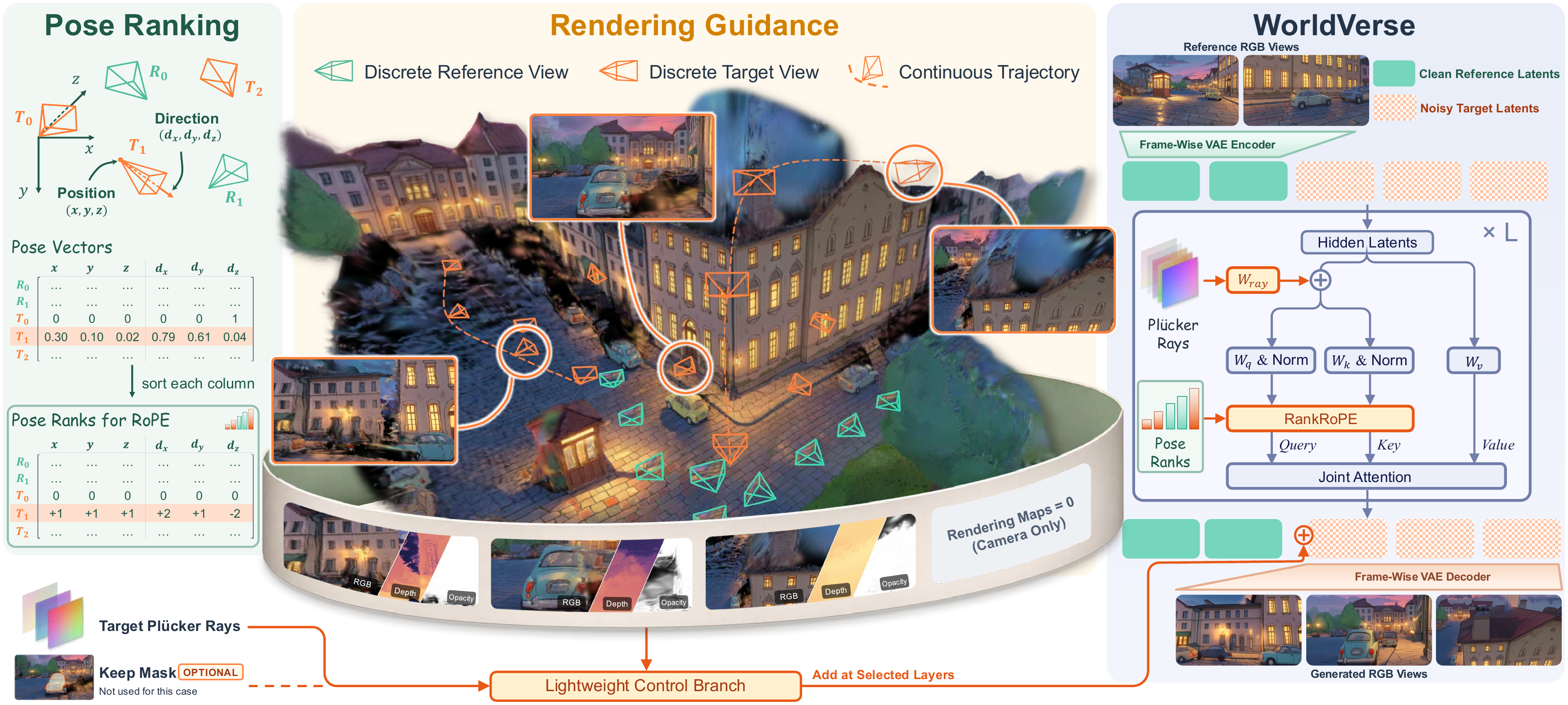}
    \vspace{-6mm}
    \caption{\textbf{Overview of \name.}
    \textbf{Left (Pose Ranking):} reference and target poses are jointly sorted per component into integer ranks centered at the first target view $T_0$.
    \textbf{Center (Rendering Guidance):} a lightweight control branch encodes target-view RGB, depth, and opacity rendered from point clouds or 3DGS under a unified 3DGS interface, along with target Pl\"ucker rays and an optional keep mask.
    \textbf{Right (\name):} DiT blocks apply joint attention over frame-wise reference and target latents, injecting Pl\"ucker rays into query/key inputs and encoding pose ranks via RankRoPE.}
    \label{fig:framework}
    \vspace{-4mm}
\end{figure*}

Given $M$ reference images $\{I_i^{\mathrm{ref}}\}_{i=1}^{M}$ (from a single image, unordered image set, or video), off-the-shelf 3D reconstruction~\cite{colmap,vggtomega,splatanything} recovers an explicit point-cloud or 3DGS prior together with the reference cameras $\{C_i^{\mathrm{ref}}\}_{i=1}^{M}$ whenever poses are not provided.
With the posed observations $\mathcal{O}=\{(I_i^{\mathrm{ref}},C_i^{\mathrm{ref}})\}_{i=1}^{M}$ and $N$ target cameras $\mathcal{C}=\{C_j\}_{j=1}^{N}$, \name jointly synthesizes the target images $\{I_j\}_{j=1}^{N}$, which can be arbitrarily organized as discrete views, continuous trajectories, or hybrid layouts.
Target-view renderings of the reconstructed 3D prior guide observed geometry, while camera conditioning completes regions lacking 3D coverage.

After reviewing preliminaries in Sec.~\ref{sec:preliminaries}, we present our frame-wise latent architecture, unified 3D rendering guidance, and Pl\"ucker ray conditioning in Sec.~\ref{sec:architecture}, introduce RankRoPE in Sec.~\ref{sec:rankrope}, detail progressive training and data curation in Sec.~\ref{sec:progressive_training}, describe autoregressive adaptation for long-horizon exploration in Sec.~\ref{sec:distillation}, and extend \name to panoramic generation in Sec.~\ref{sec:panoramic}.

\subsection{Preliminaries}
\label{sec:preliminaries}
Modern video diffusion models~\cite{hunyuanvideo,ltx,opensora,cogvideox,wan,step} pair a spatiotemporal VAE $(\mathcal{E},\mathcal{D})$ with a diffusion transformer (DiT) trained via flow matching~\cite{flowmathching}.
Temporal compression in $\mathcal{E}$ entangles adjacent frames inside shared latents, while 3D RoPE~\cite{roformer} rotates temporal \textit{query} and \textit{key} pairs with frequency $\omega_m$ to encode integer frame-index differences as relative phases $\omega_m(t_j-t_i)$.
Given a clean latent $\mathbf{z}_0$, Gaussian noise $\boldsymbol{\epsilon}$, and noise level $\sigma\in[0,1]$, flow matching constructs the linear interpolant
\begin{equation}
    \mathbf{z}_{\sigma}=(1-\sigma)\mathbf{z}_0+\sigma\boldsymbol{\epsilon},
    \qquad \boldsymbol{\epsilon}\sim\mathcal{N}(\mathbf{0},\mathbf{I}),
    \label{eq:flow_interpolant}
\end{equation}
and trains a velocity predictor $v_{\theta}$ given $\mathbf{c}$ by minimizing
\begin{equation}
    \mathcal{L}_{\mathrm{FM}}=
    \mathbb{E}\!\left[
    w(\sigma)\left\|
    v_{\theta}(\mathbf{z}_{\sigma},\sigma;\mathbf{c})
    -(\boldsymbol{\epsilon}-\mathbf{z}_0)
    \right\|_2^2\right].
    \label{eq:flow_loss}
\end{equation}

To provide explicit 3D geometric cues through the condition $\mathbf{c}$, we adopt 3DGS~\cite{gaussian_splatting} as our unified rendering representation.
3DGS models a scene with explicit 3D Gaussian primitives parameterized by position, covariance, opacity, and color; projecting and alpha-compositing these primitives in depth order produces target-view RGB, depth, and accumulated opacity maps that provide reliable geometric guidance for video diffusion~\cite{gen3c,neoverse,artifixer}.

\subsection{Model Architecture}
\label{sec:architecture}
\name represents each view with an independent frame-wise latent, whether target views are widely separated or densely sampled along a trajectory.
To achieve precise camera control, \name pairs a lightweight control branch for unified 3D rendering guidance with per-pixel Pl\"ucker ray conditioning inside the DiT backbone.

\subsubsection{Frame-Wise Latents and Joint Attention}
\label{sec:framewise_joint_attention}
In video diffusion models, temporal compression in the VAE couples adjacent frames, forcing continuous sequence generation even when only sparse target views are requested.
We remove this constraint by applying the frozen VAE independently to each view without carrying temporal context across frames:
\begin{equation}
    \mathbf{z}_i=\mathcal{E}_{\mathrm{frame}}(I_i),\qquad
    \hat{I}_i = \mathcal{D}_{\mathrm{frame}}(\hat{\mathbf{z}}_i),
    \label{eq:framewise_latents}
\end{equation}
establishing a one-to-one mapping between individual views and latent frames while preserving the pretrained spatial latent distribution.
We then concatenate clean reference latents with noisy target latents:
\begin{equation}
    \mathbf{Z}_{\sigma}=
    \bigl[
    \mathbf{z}^{\mathrm{ref}}_1,\ldots,\mathbf{z}^{\mathrm{ref}}_M,
    \mathbf{z}_{1,\sigma},\ldots,\mathbf{z}_{N,\sigma}
    \bigr],
    \label{eq:joint_latents}
\end{equation}
assigning $\sigma=0$ to reference tokens and sampled $\sigma\in[0,1]$ to target tokens supervised via Eq.~\eqref{eq:flow_loss}.
Through bidirectional joint attention, every target view simultaneously aggregates multi-view cues from all references and coordinates with co-generated target views, enabling discrete sets, continuous trajectories, and hybrid layouts in one pass.

\subsubsection{Unified 3D Rendering Guidance}
\label{sec:explicit_rendering_guidance}
3D reconstruction from reference images yields diverse explicit priors, including sparse SfM point clouds~\cite{colmap}, feed-forward point clouds~\cite{vggtomega}, feed-forward 3DGS~\cite{splatanything}, and optimized 3DGS~\cite{gaussian_splatting}.
\name unifies all of them under a single 3DGS rendering interface so that one model seamlessly benefits from diverse 3D representations, as evaluated in Sec.~\ref{sec:view_synth_priors}.

Existing 3DGS assets are rasterized directly; for point clouds, we follow SplaTAM~\cite{splatam} and center an isotropic Gaussian primitive at each retained point with its observed RGB color, fixed opacity $0.95$, and scale $\rho=\frac{z}{\sqrt{f_xf_y}}$ based on depth $z$ and focal lengths $(f_x,f_y)$.
Rasterizing at each target camera produces an RGB image, a depth map, and an accumulated opacity map indicating rendering coverage.
We further introduce a binary keep mask $m_{\mathrm{keep}}\in\{0,1\}^{H\times W}$ aligned with each target-view rendering.
At inference, users can manually designate rendered RGB regions to preserve with $m_{\mathrm{keep}}(\mathbf{u})=1$, or set $m_{\mathrm{keep}}$ to all zeros so that \name automatically revises rendering artifacts and completes missing regions based on reference observations and inter-view spatial relationships.
During training, $m_{\mathrm{keep}}$ is either randomly zeroed out or derived from agreement between the rendered RGB image and ground truth.

As illustrated in the center of Fig.~\ref{fig:framework}, a lightweight control branch~\cite{controlnet,vace,layeranimate,voyager,neoverse} encodes the rendering maps and keep mask for each target view, adds target Pl\"ucker ray embeddings to its query and key inputs, and injects residuals into selected DiT layers exclusively at target tokens.
During dedicated camera-only training in Sec.~\ref{sec:data_curation}, or whenever no 3D prior is supplied at inference, all rendering maps and the keep mask are zeroed while keeping the control branch active.

\subsubsection{Pl\"ucker Ray Conditioning}
\label{sec:implicit_camera_conditioning}
While unified 3D renderings provide strong geometric cues for target view synthesis, 3D priors reconstructed from sparse reference views inevitably leave large unobserved holes or severe artifacts.
To maintain exact camera control wherever 3D renderings are missing or degraded, we condition all reference and target tokens inside the DiT backbone on Pl\"ucker rays~\cite{cameractrl,lyra2}.
Reference cameras associate observed visual features with their 3D viewing rays so target tokens can retrieve appearance cues across co-visible regions, while target cameras specify the exact views to synthesize in unobserved regions lacking 3D coverage.

Each camera $C_i=(K_i,R_i,\mathbf{t}_i)$ specifies intrinsics $K_i\in\mathbb{R}^{3\times3}$ and camera-to-world pose $(R_i,\mathbf{t}_i)\in\mathrm{SE}(3)$.
Let $(\overline{R}_i,\overline{\mathbf{t}}_i)$ denote view $i$'s pose in the first target camera's coordinate frame, and let $s>0$ denote a shared global translation scale.
For pixel $\mathbf{u}$ with homogeneous coordinates $\widetilde{\mathbf{u}}$, we compute the unit ray direction $\mathbf{d}_{i,\mathbf{u}}$ and Pl\"ucker vector $\mathbf{p}_{i,\mathbf{u}}$:
\begin{equation}
    \mathbf{d}_{i,\mathbf{u}}=
    \frac{\overline{R}_iK_i^{-1}\widetilde{\mathbf{u}}}
    {\|\overline{R}_iK_i^{-1}\widetilde{\mathbf{u}}\|_2},\qquad
    \mathbf{p}_{i,\mathbf{u}}=
    [\mathbf{d}_{i,\mathbf{u}};\;
    (\overline{\mathbf{t}}_i/s)\times\mathbf{d}_{i,\mathbf{u}}].
    \label{eq:plucker_rays}
\end{equation}
As shown on the right of Fig.~\ref{fig:framework}, in every DiT block a zero-initialized linear projection maps each token's Pl\"ucker ray features to the hidden dimension and adds them to the \textit{query} and \textit{key} inputs before self-attention, enabling attention weights to jointly reflect visual appearance and viewing geometry.

\begin{figure}[!t]
    \centering
    \includegraphics[width=\columnwidth]{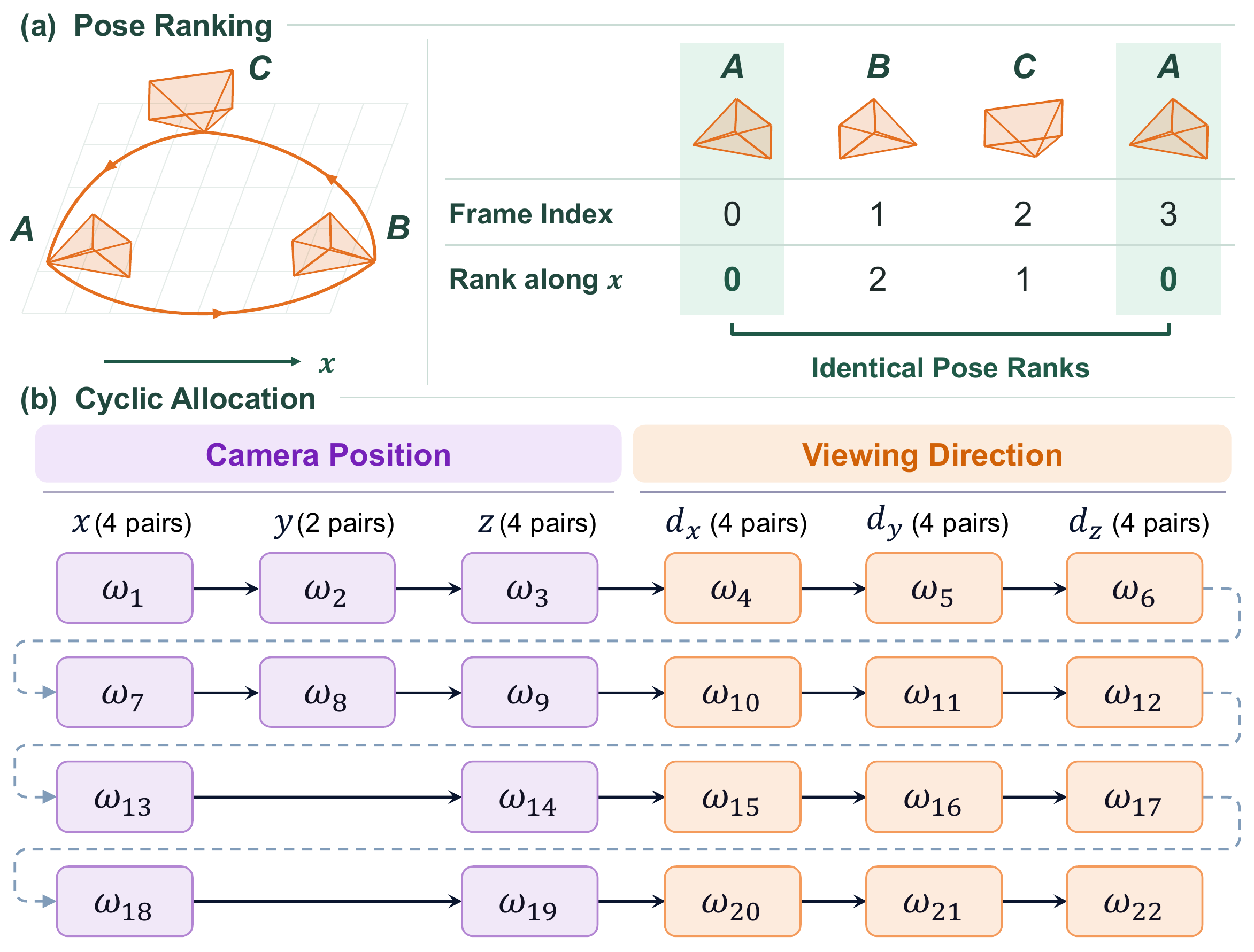}
    \vspace{-6mm}
    \caption{\textbf{Illustration of RankRoPE.}
    \textbf{(a)~Pose Ranking:} sorting poses along $A\to B\to C\to A$ gives both visits to $A$ identical ranks despite distinct frame indices.
    \textbf{(b)~Cyclic Allocation:} native 3D RoPE frequencies $\omega_1,\ldots,\omega_{22}$ cycle across $(x,y,z,d_x,d_y,d_z)$ with quotas $(4,2,4,4,4,4)$.}
    \label{fig:rankrope}
    \vspace{-4mm}
\end{figure}

\subsection{Rank-Based Rotary Positional Encoding}
\label{sec:rankrope}
Under native 3D RoPE in DiT, cross-view relative phases depend on frame-index differences: along a revisit loop $A \to B \to C \to A$ shown in Fig.~\ref{fig:rankrope}(a), the two visits to $A$ share the same pose yet differ by three in frame index, while widely separated sparse views may occupy consecutive indices.
We resolve this mismatch with Rank-Based Rotary Positional Encoding (\textbf{RankRoPE}), which replaces temporal frame indices with permutation-invariant pose ranks so relative phases depend on 3D spatial relationships among views.

\subsubsection{Pose Ranking}
\label{sec:rankrope_camera_pose}
Using normalized poses $(\overline{R}_i, \overline{\mathbf{t}}_i)$ from Sec.~\ref{sec:implicit_camera_conditioning}, we represent each of the $M+N$ reference and target views by a six-dimensional pose vector combining scaled camera position and unit forward direction $\mathbf{e}_3=(0,0,1)^\top$:
\begin{equation}
    \mathbf{x}_i = [\overline{\mathbf{t}}_i / s;\; \overline{R}_i \mathbf{e}_3] \in \mathbb{R}^6.
    \label{eq:pose_vector}
\end{equation}
As shown on the left of Fig.~\ref{fig:framework}, we sort all views jointly in ascending order along each component and assign integer ranks centered at the first target view $T_0$, yielding $\mathbf{r}_i=(r_{i,1},\ldots,r_{i,6})^\top$.
As illustrated in Fig.~\ref{fig:rankrope}(a), both visits to $A$ along $A \to B \to C \to A$ receive identical pose ranks despite distinct frame indices, supporting permutation-invariant synthesis across arbitrary view orders.

\subsubsection{Cyclic Allocation for Pose Ranks}
\label{sec:rankrope_phases}
To preserve pretrained spatial priors, RankRoPE modifies only the temporal axis of 3D RoPE while retaining native height and width encodings.
Given $P$ temporal rotary pairs per attention head, we allocate these pairs to the six rank components $(x,y,z,d_x,d_y,d_z)$ via \textit{cyclic allocation} as shown in Fig.~\ref{fig:rankrope}(b) while keeping the pretrained frequency schedule $\omega_1,\ldots,\omega_P$ unchanged:
\begin{equation}
    \omega_m = \theta^{-(m-1)/P}, \qquad m=1,\ldots,P.
    \label{eq:rank_frequency}
\end{equation}
For each spatial token in view $i$, rotary pair $m\in\{1,\ldots,P\}$ is assigned to component $\ell(m)\in\{1,\ldots,6\}$ and receives rotary phase $\phi_{i,m}=\omega_m r_{i,\ell(m)}$, yielding relative phase $\omega_m(r_{j,\ell(m)}-r_{i,\ell(m)})$ between views $i$ and $j$.

Since $\omega_m$ spans a geometric spectrum from high to low frequencies, cyclic allocation distributes fine- and coarse-grained frequencies evenly across all six pose components rather than concentrating high frequencies on a single axis.
When $P$ is not divisible by six, we assign the reduced quota to the vertical position component $y$ under the OpenCV~\cite{opencv} coordinate convention, such as $(4,2,4,4,4,4)$ for $P=22$.
In typical 3D scenes, camera motion is dominated by horizontal translation $(x,z)$ and viewing direction $(d_x,d_y,d_z)$, whereas vertical elevation mostly co-varies with horizontal motion or pitch; reducing $y$'s quota preserves full spectral capacity for the primary degrees of freedom.
Alternative quota allocations and frequency layouts are also discussed in Sec.~\ref{sec:ablation_studies}.

\subsubsection{Discussion}
\label{sec:rankrope_discussion}
\begin{figure}[!t]
    \centering
    \includegraphics[width=\columnwidth]{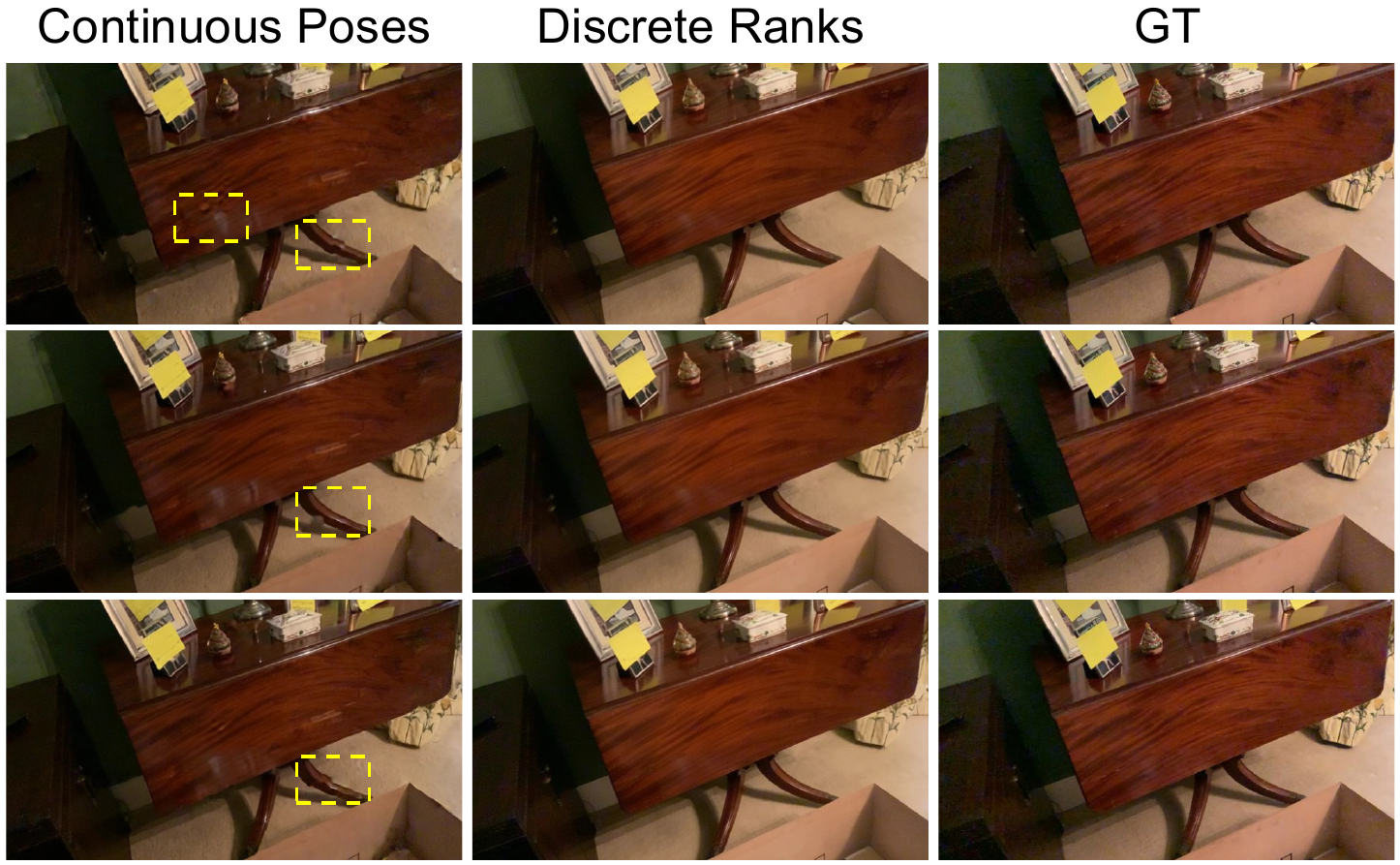}
    \vspace{-6mm}
    \caption{\textbf{Comparison between continuous poses and discrete ranks.}
    Rows show three densely sampled views along a continuous trajectory.
    The yellow boxes highlight local distortions under the continuous pose setting.}
    \label{fig:continuous_pose_vs_ranks}
    \vspace{-4mm}
\end{figure}

\noindent\textbf{Why Discrete Ranks over Continuous Poses?}
During video pretraining, native 3D RoPE uses integer frame indices so distinct frames differ by at least one unit.
Directly substituting continuous coordinates yields relative phases $\omega_m\Delta x$: along continuous trajectories, adjacent views have very small pose differences $|\Delta x|\ll 1$, producing nearly indistinguishable phases that weaken inter-frame discrimination.
Empirically, we observe that this leads to local distortions during synthesis, as shown in Fig.~\ref{fig:continuous_pose_vs_ranks}.
Discrete ranks restore unit integer steps between consecutive views while preserving pose ordering, avoiding such distortions and outperforming continuous and quantized pose encodings in Sec.~\ref{sec:ablation_studies}.

\noindent\textbf{Comparison with Other Positional Encodings.}
FrameCrafter~\cite{framecrafter} sets all temporal frame indices to zero to unlock unordered views, but nearby and distant views then share zero relative phase along this axis, forfeiting proximity cues and risking temporal jitter along continuous trajectories.
PRoPE~\cite{prope} encodes relative camera frustums via projective transformations, yet replacing 3D RoPE directly alters the pretrained attention formulation; recent world models~\cite{worldplay,dreamxworld,matrixgame35} therefore retain native 3D RoPE and add an auxiliary PRoPE branch at extra architectural and computational cost.
In contrast, RankRoPE substitutes pose ranks directly into existing pretrained rotary pairs, preserving the native 3D RoPE structure without extra branches or learnable parameters.

\subsection{Progressive Training and Data Curation}
\label{sec:progressive_training}
Replacing frame indices with pose ranks from initialization induces an abrupt phase shift that can destabilize pretrained video DiT attention.
We therefore adapt the backbone in two progressive stages while training on curated 3D-guided data.

\subsubsection{Stage I: Flexible-View Adaptation}
\label{sec:training_multiview}
To unlock flexible view layouts under native 3D RoPE, Stage~I exposes the backbone to three complementary camera layouts:
(i) monocular trajectories,
(ii) synchronized multi-view trajectories from multi-camera rigs or projected panoramas, and
(iii) hybrid sequences alternating between continuous monocular segments and synchronized multi-view groups.
Chronological order is preserved across timestamps while views within each synchronized group are randomly shuffled.
All views at timestamp $k$ share frame index $t_{k,v}=k$, relying on Pl\"ucker rays to disambiguate co-temporal cameras.
Concurrently, we train the control branch on point-cloud, 3DGS, and camera-only inputs, stabilizing geometric conditioning before modifying RoPE.

\subsubsection{Stage II: Cosine-Annealed Transition to RankRoPE}
\label{sec:training_rankrope}
Initialized from Stage~I, Stage~II transitions the temporal axis from frame indices $t_i$ to pose ranks $r_{i,\ell(m)}$ over $U$ optimizer updates via cosine annealing:
\begin{equation}
    \begin{aligned}
    \phi_{i,m}(u)&=\omega_m\bigl[(1-\lambda(u))t_i+\lambda(u)r_{i,\ell(m)}\bigr],\\
    \lambda(u)&=\frac{1-\cos\!\left(\pi\min(u/U,1)\right)}{2},
    \end{aligned}
    \label{eq:annealing_schedule}
\end{equation}
shared by both the DiT backbone and control branch, after which optimization continues under RankRoPE.
As ablated in Sec.~\ref{sec:ablation_studies}, cosine annealing outperforms activating RankRoPE abruptly on both sparse views and dense trajectories.

\subsubsection{Data Curation and Dedicated Camera-Only Training}
\label{sec:data_curation}
\noindent\textbf{Multi-Source 3D-Guided Data.}
We curate posed training data from self-collected Unreal Engine~5 (UE5) multi-trajectory panoramas with metric depth, public synthetic~\cite{tartanair,tartanground,scenescript,deepmvs}, real-world scene~\cite{dl3dv,scannet++,arkitscenes}, and object-centric~\cite{wildrgbd,omniobject3d} datasets.
From posed RGB-D observations, point clouds are back-projected on the fly and converted into Gaussians following Sec.~\ref{sec:explicit_rendering_guidance}.
For large UE5 scenes, we cluster nearby cameras into local regions and optimize local sparse-view 3DGS following ArtiFixer~\cite{artifixer}; we also construct dense-view 3DGS on a subset of scenes and apply post-reconstruction degradations (scale-shrinking cracks, color outliers, local aliasing~\cite{artifactworld}, and region-grown surface holes) to simulate real-world artifacts.
Full dataset and degradation details are provided in Sec.~\ref{app:data_curation} of the supplemental material.

\noindent\textbf{Dedicated Camera-Only Training.}
Since reconstructed point clouds and sparse-view 3DGS inevitably suffer from large unobserved holes, extreme sparsity, and severe artifacts, training solely on 3D-guided samples causes over-reliance on rasterized pixels and erodes the pretrained video prior.
We therefore allocate 40\% of training samples to the \emph{camera-only} setting, zeroing all rendering inputs and the keep mask while keeping the control branch active.
Forced to synthesize target views from posed references, Pl\"ucker rays, and RankRoPE alone, \name preserves its generative prior so it follows reconstructed 3D priors in observed regions while hallucinating coherent, persistent content across missing or corrupted regions, even remaining controllable without rendering inputs.

\subsection{Autoregressive Adaptation for Long-Horizon Exploration}
\label{sec:distillation}
To support incremental streaming generation beyond a single bidirectional window, we adapt Stage~II bidirectional \name into a 4-step autoregressive variant (\name{}-AR) via windowed fine-tuning and two-stage distillation.

\subsubsection{Windowed AR Fine-Tuning}
We partition monocular trajectories into consecutive chunks of $N_{\mathrm{c}}$ views (latents $\mathbf{z}^{(k)}$) and generate each \emph{Target} chunk conditioned on the posed reference views (\emph{Reference}), initial chunk (\emph{Sink}), and immediately preceding chunk (\emph{Tail}):
\begin{equation}
    \underbrace{\mathbf{z}^{(k)}}_{\text{Target}}
    \sim p_\theta\!\left(\cdot\,\middle|\,
        \underbrace{\mathcal{O}}_{\text{Reference}},
        \underbrace{\mathbf{z}^{(0)}}_{\text{Sink}},
        \underbrace{\mathbf{z}^{(k-1)}}_{\text{Tail}},\,
        \mathcal{C}_k\right),
    \label{eq:ar_window}
\end{equation}
where $\mathcal{C}_k$ denotes the active window's camera poses and clean context enters at $\sigma=0$ under a block-structured causal attention mask.
At the start of each window, RankRoPE recomputes active ranks and caches the clean context's keys and values across all denoising steps of the current Target.
To mitigate exposure bias when conditioning on self-generated history, we augment Sink and Tail via one-step denoising generation inspired by Lyra~2.0~\cite{lyra2}; crucially, \name's flexible view composition generates Sink and Tail directly in one pass even when non-adjacent.

\subsubsection{Two-Stage Few-Step Distillation}
We first distill the fine-tuned AR teacher and its classifier-free guidance (CFG)~\cite{cfg} into a 4-step multi-head student via PDD~\cite{pdd}, where each output head predicts the average velocity over a denoising interval in a single conditional pass.
We then refine the student via PDMD~\cite{pdmd} using Self Forcing~\cite{selfforcing}-style chunk-wise rollouts with per-chunk random exits, bidirectional real and fake score networks initialized from Stage~II, and gradient-enabled exit-step replay.
History-augmentation schedules, PDD multi-head exit integration, and replay caching details are provided in Sec.~\ref{app:ar_distillation} of the supplemental material.
As verified in Secs.~\ref{sec:ablation_studies} and~\ref{sec:efficiency}, two-stage distillation reduces sampling from 35 to 4 steps without CFG while outperforming the AR teacher across PSNR, SSIM, and LPIPS.

\subsubsection{Anchor-Guided Long-Horizon Inference}
\label{sec:long_horizon_exploration}
For open-ended exploration beyond one window without losing global consistency, bidirectional \name first synthesizes a sparse, globally consistent set of anchor views $\mathcal{O}_{\mathrm{anchor}}$ spanning the target region in a single pass.
We then augment the permanent \emph{Reference} context in Eq.~\eqref{eq:ar_window} to $\mathcal{O}_{\mathrm{aug}}=\mathcal{O}\cup\mathcal{O}_{\mathrm{anchor}}$ and run \name{}-AR chunk by chunk along arbitrary trajectories, supplying target-view 3D renderings through the control branch whenever available.
In this hybrid workflow, \emph{Tail} preserves local continuity, \emph{Sink} stabilizes long-horizon appearance, and $\mathcal{O}_{\mathrm{aug}}$ acts as global spatial memory to mitigate drift across new routes and revisits, as shown in Sec.~\ref{sec:anchor_eval}.

\subsection{Extension to Panoramic \name}
\label{sec:panoramic}
To reconstruct large-scale scenes more efficiently, we further transfer the mechanisms of \name to multi-view panorama generation.
Since each $360^\circ$ panorama inherently observes all viewing directions at its camera position, camera orientation no longer needs to be adjusted, and RankRoPE therefore omits the viewing-direction components $(d_x,d_y,d_z)$ in Eq.~\eqref{eq:pose_vector} and ranks views by camera position alone.
Correspondingly, we allocate more frequency dimensions to camera position, assigning $(8,6,8)$ temporal rotary pairs to $(x,y,z)$, respectively.
To simplify the pipeline, panoramic \name supports only point-cloud priors for rendering guidance, back-projected from reference panoramas with depth and rasterized at target cameras following Sec.~\ref{sec:explicit_rendering_guidance}.
More details and qualitative results are provided in Sec.~\ref{app:panoramic}.

\section{Experiments}
\label{sec:experiments}
We first detail our architecture, training, and distillation setup in Sec.~\ref{sec:implementation}.
We then evaluate \name across the three core capabilities of our framework: single-image world exploration and revisit spatial memory against trajectory-based world models in Sec.~\ref{sec:world_exploration}, flexible-view novel view synthesis and temporal smoothness against view-based models in Sec.~\ref{sec:flexible_view_nvs}, and sparse-view 3DGS enhancement alongside unified compatibility across diverse 3D priors in Sec.~\ref{sec:3d_prior_eval}.
Finally, we demonstrate anchor-guided long-horizon exploration in Sec.~\ref{sec:anchor_eval}, ablate key designs in Sec.~\ref{sec:ablation_studies}, and analyze model size and inference speed in Sec.~\ref{sec:efficiency}.

\subsection{Implementation Details}
\label{sec:implementation}

\subsubsection{Architecture}
We build \name on Wan2.1-I2V-14B~\cite{wan}, which comprises 40 transformer blocks with a hidden dimension of 5,120 and $P=22$ temporal rotary pairs per attention head with $\theta=10{,}000$, using the cyclic RankRoPE quotas $(4,2,4,4,4,4)$ described in Sec.~\ref{sec:rankrope_phases}.
The control branch consists of 20 blocks with a hidden dimension of 1,024 and $P=12$ temporal rotary pairs per attention head, evenly allocated via cyclic RankRoPE with quotas $(2,2,2,2,2,2)$, and injects residuals into the first 20 backbone blocks.
Sec.~\ref{sec:efficiency} gives the parameter breakdown.

\subsubsection{Multi-Resolution Bucketing and Conditioning}
During bidirectional training, we dynamically sample from buckets spanning different spatial resolutions, aspect ratios, and view counts, pairing higher resolutions with fewer views to maintain a balanced per-sample token budget.
Training resolutions range from $672\times384$ to $1024\times576$ across aspect ratios from $1{:}1$ to $16{:}9$, with lower-resolution buckets accommodating up to 60 total views (references and targets combined).
We sample camera-only inputs, point-cloud, and 3DGS renderings with probabilities of $0.4$, $0.3$, and $0.3$, respectively.
For rendering-guided samples, we also zero out depth, opacity, and keep mask with probability $0.1$ to support pre-rendered RGB inputs.

\subsubsection{Training and Distillation Schedule}
During training, only the DiT backbone and control branch are updated, while the VAE, text and CLIP image encoders, and the backbone's cross-attention layers remain frozen.
All models are trained on 64 H20 GPUs using DeepSpeed ZeRO Stage~3~\cite{zero} and sequence parallelism of size 4 ($\mathrm{SP}=4$), maintaining an exponential moving average (EMA) of trainable parameters with decay $0.999$.
Stages~I and~II each run for $10{,}000$ iterations, with the cosine transition to RankRoPE in Eq.~\eqref{eq:annealing_schedule} spanning the first $U=1{,}000$ updates of Stage~II.
We then perform windowed AR fine-tuning for $5{,}000$ iterations with chunk size $N_{\mathrm{c}}=8$ views, followed by $2{,}000$ iterations of PDD initialization.
Each of these four phases uses AdamW~\cite{adamw} with a 400-iteration linear warm-up to a constant learning rate of $10^{-5}$.
For PDMD, we alternate four fake-score updates with one student update for $200$ total iterations, using constant learning rates of $4\times10^{-7}$ for the student and $10^{-7}$ for the fake score network.
During PDD and PDMD distillation, the teacher uses a CFG scale of $3$.
At inference, \name{}-AR synthesizes each chunk in 4 denoising steps without CFG.
By default, we use an all-zero keep mask and generate at $832\times480$ (the most common baseline resolution), while \name empirically supports up to 720P ($1280\times720$) inference as shown in Sec.~\ref{sec:anchor_eval}.
Without temporal VAE compression, inference has neither $4n{+}1$ nor length constraints, allowing arbitrary view counts (e.g., 150 target views in one pass for joint multi-route generation in Fig.~\ref{fig:joint_multi_trajectory}).

\subsection{Single-Image World Exploration and Spatial Memory}
\label{sec:world_exploration}
We evaluate \name on single-image world exploration along continuous and round-trip trajectories for camera control, coherence, and revisit memory against trajectory-based models.
Sec.~\ref{app:additional_qualitative} of the supplemental material also demonstrates joint multi-route and fixed-view bullet-time synthesis.

\subsubsection{World Exploration on Orbia}
\label{sec:orbia}
Orbia~\cite{orbia} evaluates 3D consistency along camera trajectories that explore and revisit a scene from a single reference image.
Alongside camera control, visual quality, and temporal stability, it tests whether surfaces visible in the input image remain consistent from novel viewpoints and on return, whether newly generated regions retain their appearance and geometry when revisited, and whether the generated views agree in 3D.
Following our unified 3D-prior paradigm, we reconstruct a 3DGS prior from the reference image using SplatAnything~\cite{splatanything}.
As shown in Table~\ref{tab:orbia}, \name ranks second overall (77.41) and first among open-source models, 2.17 points ahead of WorldCrafter~\cite{worldcrafter}.
Within the open-source group, \name leads in Control Alignment (91.71), Temporal Stability (68.28), Input Preservation (78.13), and Generated-Content Persistence (87.88).
The latter two scores reflect how well \name preserves both surfaces visible in the reference image and newly generated regions when the camera returns.
\begin{table*}[!t]
    \centering
    \caption{\textbf{Single-image world exploration on Orbia~\cite{orbia}.}
    We report scores across all 720 cases from the \href{https://orbia-bench.github.io/\#leaderboard}{Orbia v1.1 leaderboard}.
    The abbreviated Gen. Persist. denotes Generated-Content Persistence.
    Higher is better for all metrics.
    We highlight the \bestscore{best} and \secondscore{second-best} scores in each column across both groups.}
    \label{tab:orbia}
    \setlength{\tabcolsep}{4mm}
    \begin{tabular}{@{}l*{7}{c}@{}}
        \toprule
        Method & Overall & \shortstack[c]{Control\\Alignment} & \shortstack[c]{Visual\\Quality} &
        \shortstack[c]{Input\\Preservation} & \shortstack[c]{Gen.\\Persist.} & \shortstack[c]{3D Self-\\Consistency} & \shortstack[c]{Temporal\\Stability} \\
        \midrule
        \rowcolor[gray]{0.93}[0pt][0pt]
        \multicolumn{8}{@{}l@{}}{\textit{Closed-source models}} \\
        HappyOyster~\cite{happyoyster}  & 55.69 & 60.35 & 64.44 & 50.09 & 41.85 & 61.23 & 48.67 \\
        Genie 3~\cite{genie3}           & 58.84 & 53.58 & 72.15 & 53.10 & 50.01 & 63.52 & 56.34 \\
        Canova-Space                    & 75.59 & 88.02 & 72.03 & \secondscore{78.16} & 84.59 & 68.12 & 64.98 \\
        Atlas~\cite{atlas}              & \bestscore{81.19} & \bestscore{93.21} & \bestscore{74.98} & \bestscore{81.35} & \bestscore{90.59} & \bestscore{74.02} & \bestscore{74.76} \\
        \midrule
        \rowcolor[gray]{0.93}[0pt][0pt]
        \multicolumn{8}{@{}l@{}}{\textit{Open-source models}} \\
        LingBot-World v2~\cite{lingbotworldv2} & 57.98 & 56.72 & 73.36 & 52.87 & 47.08 & 58.97 & 51.18 \\
        AlayaWorld~\cite{alayaworld}   & 59.11 & 61.38 & 67.46 & 66.77 & 52.10 & 61.17 & 47.08 \\
        Matrix-Game 3.5~\cite{matrixgame35} & 60.88 & 62.41 & 71.50 & 62.01 & 58.83 & 56.55 & 50.48 \\
        Gen3C~\cite{gen3c}              & 64.50 & 75.27 & 62.45 & 73.32 & 66.95 & 63.15 & 51.51 \\
        Echo-WM~\cite{echowm}           & 66.06 & 69.97 & 72.75 & 59.97 & 59.14 & 68.05 & 59.54 \\
        EVOKE~\cite{alayaevoke}         & 67.79 & 69.22 & \secondscore{74.32} & 64.40 & 65.45 & 69.83 & 60.59 \\
        Lyra 2.0~\cite{lyra2}           & 68.25 & 81.43 & 67.85 & 65.06 & 68.76 & 64.51 & 57.88 \\
        AnyFlow 2.0~\cite{anyflow2}     & 70.68 & 81.63 & 74.12 & 62.58 & 62.90 & 67.29 & 64.22 \\
        SolarWM-H3~\cite{solarwm}       & 70.74 & 79.70 & 72.29 & 64.21 & 68.23 & 71.34 & 63.13 \\
        WorldCrafter~\cite{worldcrafter} & 75.24 & 85.77 & 70.46 & 74.54 & 84.14 & \secondscore{73.95} & 66.47 \\
        \name (Ours)                    & \secondscore{77.41} & \secondscore{91.71} & 70.10 & 78.13 & \secondscore{87.88} & 72.86 & \secondscore{68.28} \\
        \bottomrule
    \end{tabular}
    \vspace{-4mm}
\end{table*}

\begin{table}[!t]
    \centering
    \caption{\textbf{Scene Revisit on WorldExam~\cite{worldexam}.}
    Baseline results are from the camera-driven evaluation in WorldExam.
    We highlight the \bestscore{best} and \secondscore{second-best} scores in each column.}
    \label{tab:worldexam_static}
    \setlength{\tabcolsep}{3pt}
    \begin{tabular}{@{}l*{5}{c}@{}}
        \toprule
        Method & Success$\uparrow$ & PSNR$\uparrow$ & LPIPS$\downarrow$ & SSIM$\uparrow$ & Score$\uparrow$ \\
        \midrule
        TrajectoryCrafter~\cite{trajectorycrafter} & \bestscore{1.000} & 19.08 & 0.240 & 0.545 & 82.86 \\
        ReCamMaster~\cite{recammaster}             & 0.815 & 16.02 & 0.353 & 0.415 & 62.14 \\
        Voyager~\cite{voyager}                     & \secondscore{0.995} & 16.88 & 0.388 & 0.466 & 75.75 \\
        FantasyWorld~\cite{fantasyworld}           & 0.560 & 15.41 & 0.323 & 0.374 & 42.21 \\
        NeoVerse~\cite{neoverse}                   & \bestscore{1.000} & \secondscore{21.72} & \secondscore{0.141} & \secondscore{0.662} & \secondscore{88.97} \\
        InSpatio-World (1.3B)~\cite{inspatio}      & \bestscore{1.000} & 20.79 & 0.224 & 0.606 & 85.63 \\
        \midrule
        \name (Ours)                               & \bestscore{1.000} & \bestscore{26.69} & \bestscore{0.086} & \bestscore{0.819} & \bestscore{94.88} \\
        \bottomrule
    \end{tabular}
    \vspace{-4mm}
\end{table}

\subsubsection{Scene Revisit on WorldExam}
\label{sec:spatial_memory}
To isolate round-trip spatial memory, we evaluate \name on the Scene Revisit task from WorldExam~\cite{worldexam} using the same single-image SplatAnything 3DGS setup, where the camera leaves the initial view and returns along a round-trip trajectory.
For each trajectory, WorldExam verifies return success and compares the initial reference image with the closest return frame using PSNR, LPIPS, and SSIM.
As shown in Table~\ref{tab:worldexam_static}, \name matches the best return success rate (1.000) while outperforming all baselines across every fidelity metric, achieving 26.69\,dB PSNR (+4.97\,dB over NeoVerse), 0.819 SSIM, 0.086 LPIPS, and a Scene Revisit score of 94.88.
\begin{table}[!t]
    \centering
    \caption{\textbf{Sparse-view novel view synthesis.}
    We highlight the \bestscore{best} and \secondscore{second-best} scores in each column.}
    \label{tab:six_view_nvs}
    \setlength{\tabcolsep}{2pt}
    \begin{tabular}{@{}l*{6}{c}@{}}
        \toprule
        & \multicolumn{3}{c}{DL3DV~\cite{dl3dv}} & \multicolumn{3}{c}{Mip-NeRF~360~\cite{mipnerf360}} \\
        \cmidrule(lr){2-4}\cmidrule(lr){5-7}
        Method & PSNR$\uparrow$ & SSIM$\uparrow$ & LPIPS$\downarrow$
               & PSNR$\uparrow$ & SSIM$\uparrow$ & LPIPS$\downarrow$ \\
        \midrule
        SEVA~\cite{seva}               & 16.88 & \secondscore{0.542} & 0.376 & 15.83 & \bestscore{0.359} & \secondscore{0.447} \\
        FrameCrafter~\cite{framecrafter} & 15.84 & 0.464 & 0.441 & 15.19 & 0.292 & 0.527 \\
        AnyRecon~\cite{anyrecon}       & 16.78 & 0.491 & 0.400 & 16.33 & 0.334 & 0.490 \\
        FixAnything~\cite{fixanything} & 15.09 & 0.438 & 0.524 & 15.28 & 0.302 & 0.485 \\
        \midrule
        \name{}-AR (Ours)              & \secondscore{17.55} & 0.530 & \secondscore{0.356} & \secondscore{16.53} & 0.331 & \bestscore{0.445} \\
        \name (Ours)                   & \bestscore{18.52} & \bestscore{0.558} & \bestscore{0.344} & \bestscore{17.04} & \secondscore{0.346} & 0.472 \\
        \bottomrule
    \end{tabular}
    \vspace{-4mm}
\end{table}

\subsection{Flexible-View Novel View Synthesis}
\label{sec:flexible_view_nvs}
Here, we test whether \name reconciles arbitrary target-view composition with temporal smoothness against view-based baselines on 15 held-out scenes from DL3DV~\cite{dl3dv} and 9 scenes from Mip-NeRF~360~\cite{mipnerf360}.
Since SEVA~\cite{seva} generates square images, we resize or center-crop all predictions to $480\times480$ for the quantitative comparisons, ensuring a fair comparison over the same field of view.

\subsubsection{Sparse-View Novel View Synthesis}
\label{sec:sparse_view_nvs}

\begin{figure*}[!t]
    \centering
    \includegraphics[width=\textwidth]{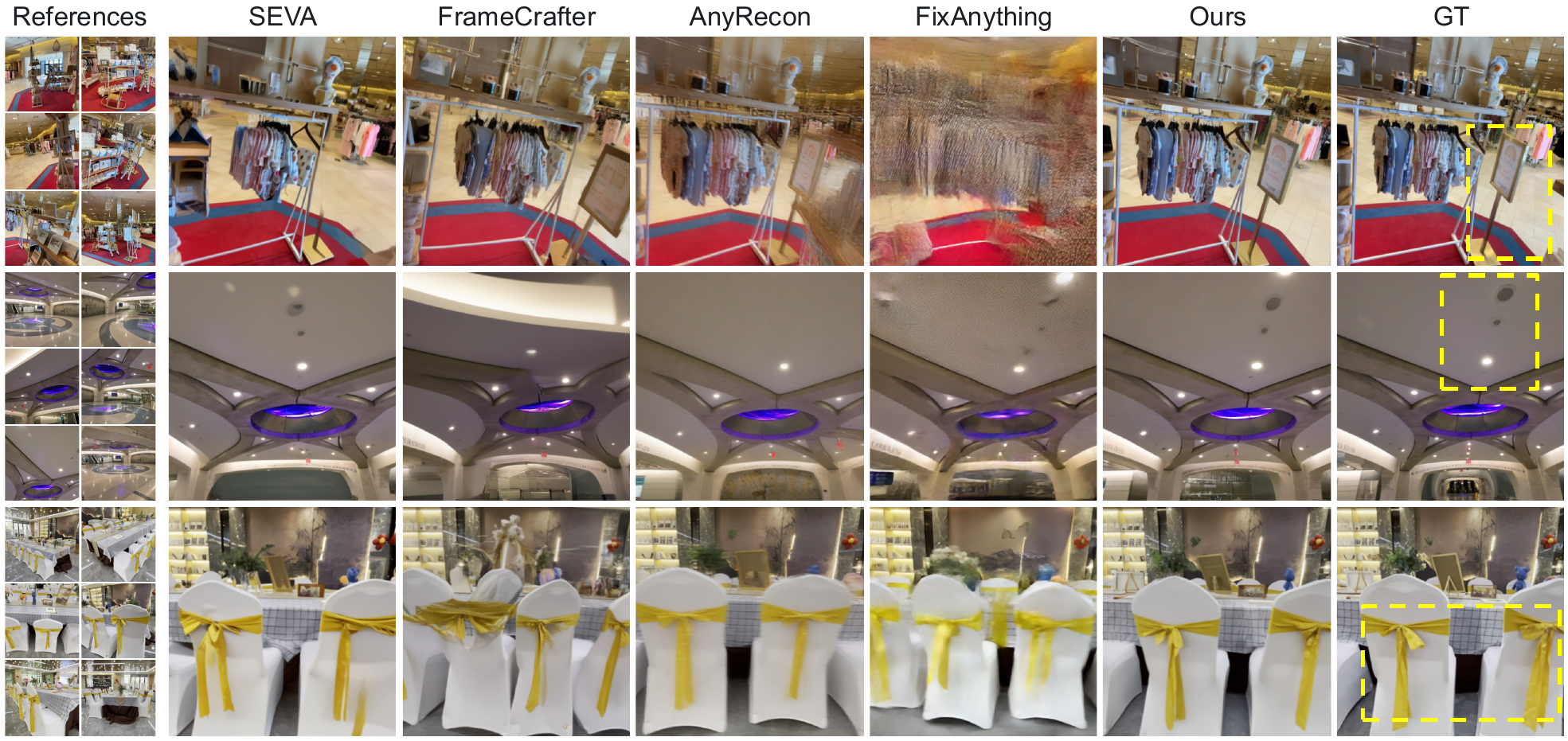}
    \vspace{-6mm}
    \caption{\textbf{Sparse-view novel view synthesis.} Each row shows six reference images at left and predictions from five methods at the same target camera. Dashed boxes in the ground-truth target image (GT) highlight details for comparison.}
    \label{fig:six_view_nvs}
    \vspace{-4mm}
\end{figure*}

For DL3DV, we follow the view-splitting strategy of FSGS~\cite{fsgs}, reserving every eighth registered view for testing and uniformly selecting six reference views from the remaining views.
For Mip-NeRF~360, we adopt the six-view training and test split released by ReconFusion~\cite{reconfusion}.
For methods that leverage explicit 3D priors, namely AnyRecon~\cite{anyrecon}, FixAnything~\cite{fixanything}, and \name, we use VGGT-$\Omega$~\cite{vggtomega} to reconstruct a shared point cloud and estimate poses from the six reference images, align these estimated reference poses to the ground-truth coordinate frame, and render the point cloud at the ground-truth target cameras, allowing these methods to operate pose-free on the reference views.
We report PSNR, SSIM, and LPIPS in Table~\ref{tab:six_view_nvs}, where \name outperforms all baselines on DL3DV, while its autoregressive variant \name{}-AR also surpasses every baseline on DL3DV in PSNR and LPIPS and achieves the lowest LPIPS on Mip-NeRF~360.
Fig.~\ref{fig:six_view_nvs} qualitatively confirms that \name faithfully preserves fine scene structure and layout, including the freestanding sign and the chair-back bows highlighted in the ground-truth views.
\begin{table}[!t]
    \centering
    \caption{\textbf{Effect of target-view order on densely sampled DL3DV trajectory segments.}
    $E_{\mathrm{warp}}$ denotes Flow Warping Error and $E_{\mathrm{cycle}}$ denotes Flow Cycle Error in pixels.
    We highlight the \bestscore{best} and \secondscore{second-best} scores in each column.
    }
    \label{tab:target_view_order}
    \setlength{\tabcolsep}{5.5pt}
    \begin{tabular}{@{}l*{5}{c}@{}}
        \toprule
        Method & \shortstack[r]{PSNR$\uparrow$} & SSIM$\uparrow$ & LPIPS$\downarrow$ & $E_{\mathrm{warp}}\downarrow$ & \shortstack[r]{$E_{\mathrm{cycle}}\downarrow$} \\
        \midrule
        \rowcolor[gray]{0.93}[0pt][0pt]
        \multicolumn{6}{@{}l@{}}{\textit{Sequential order}} \\
        SEVA~\cite{seva}                   & 17.04 & \secondscore{0.592} & 0.345 & \secondscore{0.026} & 1.096 \\
        FrameCrafter~\cite{framecrafter}   & 14.31 & 0.418 & 0.591 & 0.118 & 10.399 \\
        AnyRecon~\cite{anyrecon}           & \secondscore{17.62} & 0.548 & \secondscore{0.343} & \secondscore{0.026} & 1.081 \\
        FixAnything~\cite{fixanything}     & 17.36 & 0.553 & 0.352 & 0.035 & \secondscore{0.995} \\
        \name (Ours)                       & \bestscore{18.77} & \bestscore{0.605} & \bestscore{0.289} & \bestscore{0.019} & \bestscore{0.892} \\
        \midrule
        \rowcolor[gray]{0.93}[0pt][0pt]
        \multicolumn{6}{@{}l@{}}{\textit{Shuffled order}} \\
        SEVA~\cite{seva}                   & 17.00 & \secondscore{0.596} & 0.347 & \secondscore{0.026} & \secondscore{1.075} \\
        FrameCrafter~\cite{framecrafter}   & 14.41 & 0.425 & 0.585 & 0.106 & 8.771 \\
        AnyRecon~\cite{anyrecon}           & \secondscore{17.58} & 0.548 & \secondscore{0.346} & 0.038 & 1.141 \\
        FixAnything~\cite{fixanything}     & 13.96 & 0.432 & 0.556 & 0.137 & 24.295 \\
        \name (Ours)                       & \bestscore{18.82} & \bestscore{0.607} & \bestscore{0.286} & \bestscore{0.019} & \bestscore{0.863} \\
        \bottomrule
    \end{tabular}
    \vspace{-4mm}
\end{table}

\subsubsection{Permutation Invariance and Temporal Smoothness}
\label{sec:permutation_invariance}
Beyond unordered sparse views, we test whether frame-wise latents and RankRoPE preserve temporal smoothness along dense trajectories regardless of target-view ordering.
From the evaluated DL3DV scenes, we select densely sampled trajectory segments and synthesize each segment conditioned on the same six reference images from Sec.~\ref{sec:sparse_view_nvs} against the same four baselines.
Each method generates every segment twice: once with target views arranged in \emph{sequential order} along the trajectory and once in \emph{shuffled order}, after which the generated views are restored to trajectory order for evaluation.

PSNR, SSIM, and LPIPS compare each generated frame with the ground-truth target image at the same target camera.
Following~\cite{consistent}, Flow Warping Error ($E_{\mathrm{warp}}$) measures the mean absolute RGB difference over visible pixels between adjacent generated frames after warping with optical flow from the ground-truth frames.
Following WorldExam~\cite{worldexam}, Flow Cycle Error ($E_{\mathrm{cycle}}$) measures the forward-backward flow endpoint error in pixels between adjacent frames.

As shown in Table~\ref{tab:target_view_order}, \name leads all five metrics in both sequential and shuffled orders.
Trajectory-based baselines such as FixAnything degrade sharply under shuffled order, whereas the view-based baseline FrameCrafter exhibits poor temporal smoothness in both settings; in contrast, \name maintains virtually unchanged quality and temporal smoothness regardless of target-view ordering.

\subsection{3DGS Enhancement and Diverse Prior Compatibility}
\label{sec:3d_prior_eval}
In this section, we evaluate how effectively \name enhances sparse-view 3DGS renderings across varying observation counts and adapts across diverse 3D priors.

\subsubsection{Sparse-View 3DGS Enhancement}
\label{sec:rendering_enhancement}
\begin{figure*}[!t]
    \centering
    \includegraphics[width=\textwidth]{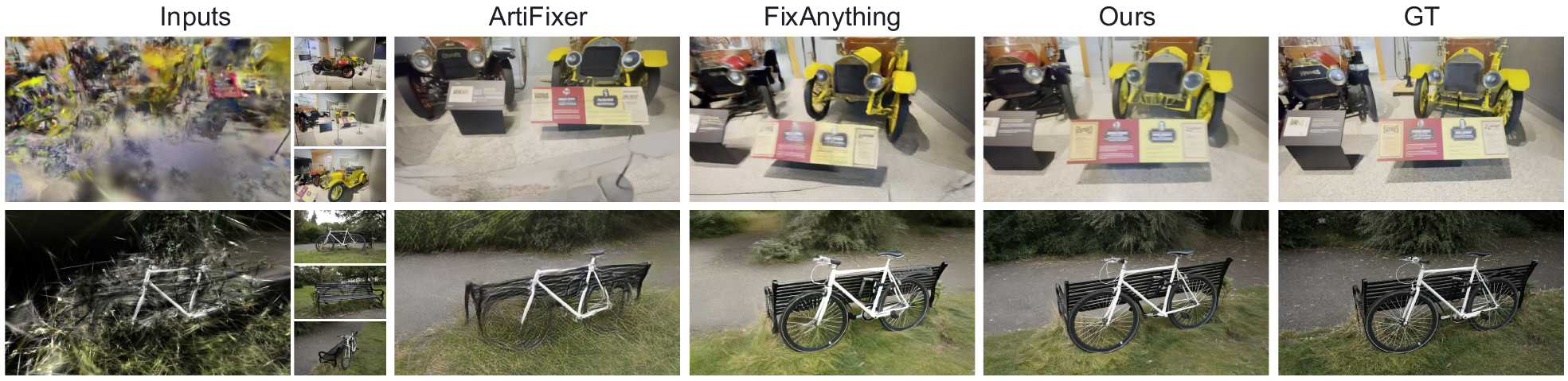}
    \vspace{-6mm}
    \caption{\textbf{Sparse-view 3DGS enhancement.} The input panel pairs the raw target-view rendering with the three reference images used for reconstruction. The remaining columns compare ArtiFixer, FixAnything, and \name with the ground-truth target image (GT) on DL3DV (top) and Mip-NeRF~360 (bottom).}
    \label{fig:three_view_gs_enhancement}
    \vspace{-4mm}
\end{figure*}

\begin{table*}[!t]
    \centering
    \caption{\textbf{Sparse-view 3DGS enhancement.}
    We highlight the \bestscore{best} and \secondscore{second-best} scores in each column.}
    \label{tab:sparse_3dgs_enhancement}
    \setlength{\tabcolsep}{8pt}
    \begin{tabular}{@{}l*{3}{ccc}@{}}
        \toprule
        & \multicolumn{3}{c}{3 Reference Views} & \multicolumn{3}{c}{6 Reference Views} & \multicolumn{3}{c}{9 Reference Views} \\
        \cmidrule(lr){2-4}\cmidrule(lr){5-7}\cmidrule(lr){8-10}
        Method & PSNR $\uparrow$ & SSIM $\uparrow$ & LPIPS $\downarrow$
               & PSNR $\uparrow$ & SSIM $\uparrow$ & LPIPS $\downarrow$
               & PSNR $\uparrow$ & SSIM $\uparrow$ & LPIPS $\downarrow$ \\
        \midrule
        \rowcolor[gray]{0.93}[0pt][0pt]
        \multicolumn{10}{@{}l@{}}{\textit{DL3DV}} \\
        3DGS~\cite{gaussian_splatting}  & 11.67 & 0.349 & 0.646 & 13.37 & 0.393 & 0.606 & 14.43 & 0.438 & 0.573 \\
        Difix3D+~\cite{difix}           & 11.76 & 0.365 & 0.597 & 13.46 & 0.423 & 0.551 & 14.57 & 0.471 & 0.505 \\
        GenFusion~\cite{genfusion}      & 12.45 & 0.425 & 0.622 & 13.19 & 0.449 & 0.595 & 13.89 & 0.474 & 0.565 \\
        GSFixer~\cite{gsfixer}          & 12.09 & 0.353 & 0.630 & 12.97 & 0.382 & 0.599 & 13.05 & 0.382 & 0.598 \\
        ArtiFixer~\cite{artifixer}      & \secondscore{13.66} & \secondscore{0.445} & 0.576
                                        & 15.06 & 0.479 & 0.513 & 16.85 & 0.546 & 0.446 \\
        ArtifactWorld~\cite{artifactworld} & 13.06 & 0.406 & 0.666 & 14.15 & 0.439 & 0.634 & 15.38 & 0.479 & 0.596 \\
        FixAnything~\cite{fixanything}  & 13.21 & 0.406 & 0.592 & 14.25 & 0.430 & 0.561 & 15.27 & 0.465 & 0.531 \\
        \name{}-AR (Ours)               & 13.51 & 0.430 & \secondscore{0.554}
                                        & \secondscore{15.25} & \secondscore{0.490} & \secondscore{0.466}
                                        & \secondscore{17.20} & \secondscore{0.564} & \secondscore{0.383} \\
        \name (Ours)                    & \bestscore{16.35} & \bestscore{0.527} & \bestscore{0.463}
                                        & \bestscore{18.18} & \bestscore{0.589} & \bestscore{0.369}
                                        & \bestscore{19.59} & \bestscore{0.642} & \bestscore{0.314} \\
        \midrule
        \rowcolor[gray]{0.93}[0pt][0pt]
        \multicolumn{10}{@{}l@{}}{\textit{Mip-NeRF~360}} \\
        3DGS~\cite{gaussian_splatting}  & 13.19 & 0.291 & 0.601 & 15.35 & 0.395 & 0.521 & 17.22 & 0.481 & 0.460 \\
        Difix3D+~\cite{difix}           & 13.65 & 0.286 & 0.542 & 15.78 & 0.386 & 0.459 & 17.52 & 0.462 & 0.403 \\
        GenFusion~\cite{genfusion}      & 13.90 & 0.312 & 0.583 & 15.43 & 0.363 & 0.518 & 17.12 & 0.408 & 0.463 \\
        GSFixer~\cite{gsfixer}          & 13.72 & 0.275 & 0.580 & 15.70 & 0.346 & 0.498 & 17.29 & 0.404 & 0.444 \\
        ArtiFixer~\cite{artifixer}      & 15.34 & 0.347 & 0.556 & 16.76 & 0.401 & 0.504 & 18.31 & 0.446 & 0.466 \\
        ArtifactWorld~\cite{artifactworld} & 15.88 & 0.329 & 0.597 & \secondscore{18.18} & 0.409 & 0.500 & \secondscore{19.50} & 0.460 & 0.452 \\
        FixAnything~\cite{fixanything}  & 14.67 & 0.308 & 0.526 & 16.04 & 0.364 & 0.449 & 16.85 & 0.405 & 0.400 \\
        \name{}-AR (Ours)         & \secondscore{16.14} & \secondscore{0.361} & \bestscore{0.472} & 17.94 & \secondscore{0.431} & \bestscore{0.398} & 19.44 & \secondscore{0.488} & \bestscore{0.347} \\
        \name (Ours)              & \bestscore{16.93} & \bestscore{0.382} & \secondscore{0.507}
                           & \bestscore{19.11} & \bestscore{0.471} & \secondscore{0.422}
                           & \bestscore{20.68} & \bestscore{0.533} & \secondscore{0.368} \\
        \bottomrule
    \end{tabular}
    \vspace{-4mm}
\end{table*}

\begin{table}[!t]
    \centering
    \caption{\textbf{Sparse-view novel view synthesis with diverse 3D priors.}
    We highlight the \bestscore{best} and \secondscore{second-best} scores in each column.}
    \label{tab:geometric_priors}
    \setlength{\tabcolsep}{10pt}
    \begin{tabular}{@{}l*{3}{c}@{}}
        \toprule
        3D Prior & PSNR$\uparrow$ & SSIM$\uparrow$ & LPIPS$\downarrow$ \\
        \midrule
        Camera Only                 & 17.14 & 0.527 & 0.418 \\
        COLMAP~\cite{colmap}  & 18.32 & \secondscore{0.580} & 0.375 \\
        VGGT-$\Omega$~\cite{vggtomega}  & \secondscore{18.34} & 0.565 & \secondscore{0.364} \\
        SplatAnything~\cite{splatanything}          & \bestscore{18.49} & 0.570 & \bestscore{0.360} \\
        Optimized 3DGS~\cite{gaussian_splatting}    & 18.18 & \bestscore{0.589} & 0.369 \\
        \bottomrule
    \end{tabular}
    \vspace{-4mm}
\end{table}

Building on the same DL3DV and Mip-NeRF~360 scenes from Sec.~\ref{sec:sparse_view_nvs}, all methods here operate on their official default resolutions without the square-crop constraint, while \name and \name{}-AR are evaluated at $832\times480$.
To test how effectively each method revises rendering artifacts under both sparser and denser observations, we extend the 6-view split to include 3- and 9-view settings using the same FSGS and ReconFusion selection protocols, keeping the target views fixed across reference counts.
For DL3DV, we adapt the sparse 3DGS construction used by FixAnything~\cite{fixanything}, initializing a random point cloud and optimizing it with \texttt{gsplat}~\cite{gsplat} for 7,000 iterations using only the selected reference images.
For Mip-NeRF~360, we initialize each 3DGS from the official COLMAP reconstruction after filtering out points unseen by the selected reference views, and optimize it for 10,000 iterations using only the selected reference images.
We compare raw renderings against Difix3D+~\cite{difix}, GenFusion~\cite{genfusion}, GSFixer~\cite{gsfixer}, ArtiFixer~\cite{artifixer}, ArtifactWorld~\cite{artifactworld}, FixAnything~\cite{fixanything}, and our methods.

As reported in Table~\ref{tab:sparse_3dgs_enhancement}, across all three reference counts on both DL3DV and Mip-NeRF~360, \name consistently achieves the highest PSNR and SSIM, exceeding the strongest baseline by 2.69\,dB on three-view DL3DV, while \name{}-AR ranks second across all 6- and 9-view metrics on DL3DV and achieves the lowest LPIPS across all three reference counts on Mip-NeRF~360.
In the challenging three-view examples of Fig.~\ref{fig:three_view_gs_enhancement} with heavily corrupted 3DGS renderings, \name cleanly recovers the yellow car outline and bicycle wheels.

\subsubsection{View Synthesis across Diverse 3D Priors}
\label{sec:view_synth_priors}
Here, we evaluate how well \name adapts across diverse 3D priors on the same six-view DL3DV scenes.
Table~\ref{tab:geometric_priors} compares five settings from the same six reference images: \emph{Camera Only} (without any 3D prior), sparse point clouds from \emph{COLMAP}~\cite{colmap} (official reconstructions after filtering out points unseen by the reference views), feed-forward point clouds from \emph{VGGT-$\Omega$}~\cite{vggtomega}, feed-forward 3DGS from \emph{SplatAnything}~\cite{splatanything}, and per-scene \emph{Optimized 3DGS}~\cite{gaussian_splatting}, which reuses the six-view DL3DV result from Table~\ref{tab:sparse_3dgs_enhancement}.

\begin{figure*}[!t]
    \centering
    \includegraphics[width=\textwidth]{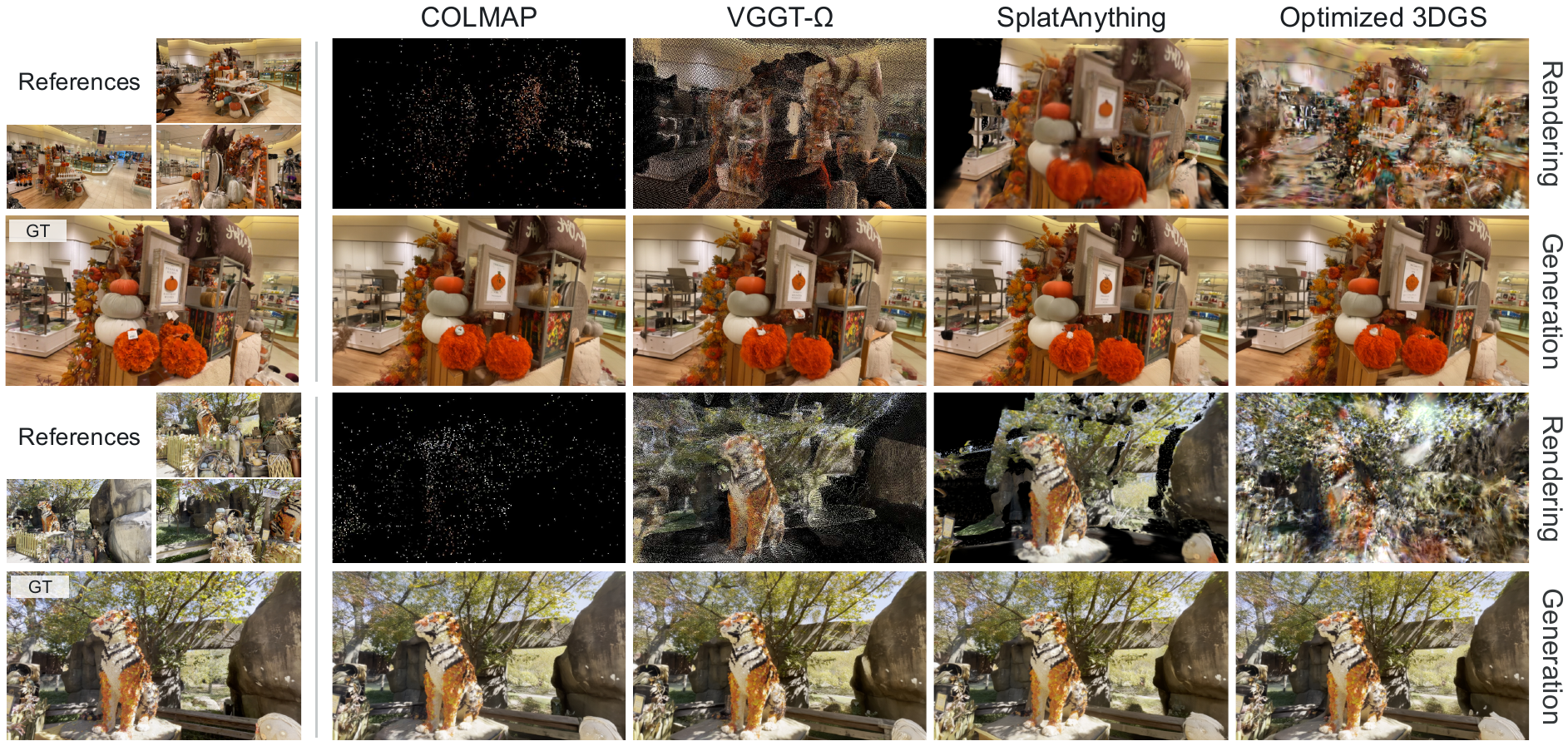}
    \vspace{-6mm}
    \caption{\textbf{View synthesis with diverse 3D priors.} The left column shows the three reference images and the ground-truth target image (GT). For each scene, the upper row shows renderings of two point clouds and two 3DGS reconstructions. The lower row shows the corresponding outputs from \name.}
    \label{fig:input_representations}
    \vspace{-3mm}
\end{figure*}

Even without any 3D prior, \name performs novel view synthesis reliably under \emph{Camera Only}, and improves consistently across all three metrics whenever any 3D prior is supplied.
Notably, even highly sparse \emph{COLMAP} point clouds raise PSNR by 1.18\,dB to 18.32\,dB and lift SSIM from 0.527 to 0.580, closely matching denser \emph{VGGT-$\Omega$} point clouds.
Among the 3DGS priors, \emph{SplatAnything} reaches 18.49\,dB PSNR and lowers LPIPS from 0.418 to 0.360, while \emph{Optimized 3DGS} attains the strongest structural fidelity at 0.589 SSIM.
Fig.~\ref{fig:input_representations} confirms that the pumpkin display and tiger statue remain accurately aligned across all four priors, even where \emph{COLMAP} projections cover only a tiny fraction of the view.

\begin{figure*}[!t]
    \centering
    \includegraphics[width=0.97\textwidth]{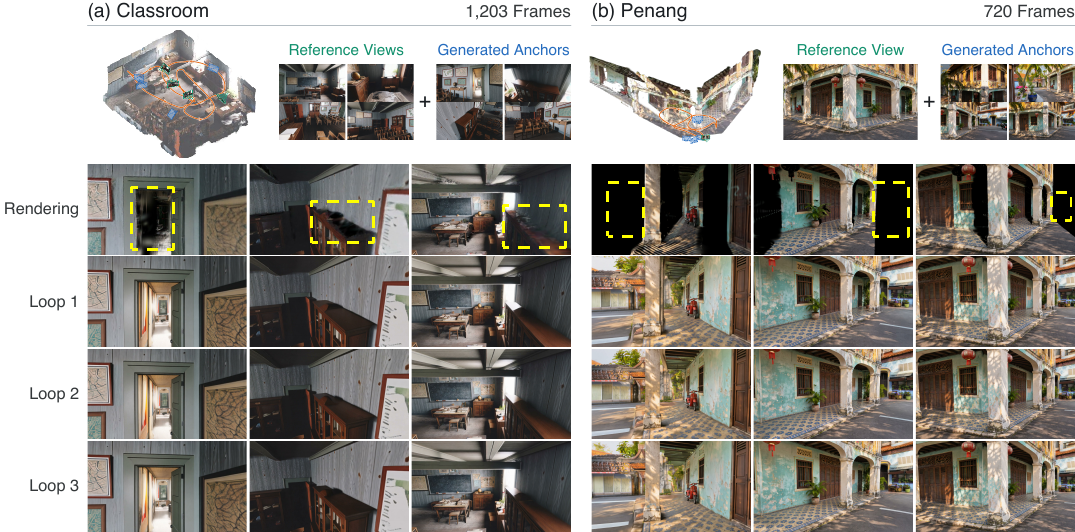}
    \vspace{-3mm}
    \caption{\textbf{Anchor-guided long-horizon exploration over three loops at 720P.}
    For (a) Classroom and (b) Penang, the top row shows the camera trajectory (orange), reference view(s) (green), and anchors generated by bidirectional \name (blue).
    Each column below compares a 3DGS rendering with \name{}-AR outputs at the same pose across all three loops.
    Yellow boxes highlight missing or degraded regions in the renderings.}
    \label{fig:anchor_guided_long_horizon}
    \vspace{-5mm}
\end{figure*}

\subsection{Anchor-Guided Long-Horizon Exploration}
\label{sec:anchor_eval}
To demonstrate the anchor-guided workflow in Sec.~\ref{sec:long_horizon_exploration}, we evaluate \name{}-AR at $1280\times720$ resolution on two scenes in Fig.~\ref{fig:anchor_guided_long_horizon}: a multi-view indoor 3DGS scene, Classroom~(a), and a single-image outdoor scene, Penang~(b).
Following our hybrid pipeline, we first apply bidirectional \name to synthesize a sparse, globally consistent set of anchor views, targeting low-quality and hollow regions in~(a) or expanding scene coverage from a single input view in~(b).
We then augment the reference views with these anchors and roll out \name{}-AR continuously for three loops in a single streaming pass per scene, generating 1,203 frames for Classroom and 720 frames for Penang.

These rollouts highlight two key advantages of our framework.
First, thanks to \name's flexible view organization, anchor views can be placed freely wherever rendering quality is degraded or surrounding coverage needs to be expanded, without generating transition frames.
Second, augmenting the reference context equips \name{}-AR with persistent spatial memory: across all three loops in Fig.~\ref{fig:anchor_guided_long_horizon}, even where the 3DGS rendering provides virtually no geometric cues (yellow boxes), the generated anchors supply consistent memory so \name{}-AR traverses freely while every revisit reproduces coherent appearance and structure.

\subsection{Ablation Studies}
\label{sec:ablation_studies}
In this section, we ablate our core design choices, covering RankRoPE's positional formulation and schedule, few-step autoregressive distillation, and the optional keep mask.
\begin{table*}[!t]
    \centering
    \caption{\textbf{Ablation of RankRoPE design.}
    We highlight the \bestscore{best} and \secondscore{second-best} scores in each column.}
    \label{tab:rankrope_ablation}
    \setlength{\tabcolsep}{9pt}
    \begin{tabular}{@{}l*{8}{c}@{}}
        \toprule
        & \multicolumn{3}{c}{Sparse Views} & \multicolumn{5}{c}{Dense Trajectories} \\
        \cmidrule(lr){2-4}\cmidrule(lr){5-9}
        Variant & PSNR$\uparrow$ & SSIM$\uparrow$ & LPIPS$\downarrow$
                & PSNR$\uparrow$ & SSIM$\uparrow$ & LPIPS$\downarrow$
                & $E_{\mathrm{warp}}\downarrow$ & $E_{\mathrm{cycle}}\downarrow$ \\
        \midrule
        \rowcolor[gray]{0.93}[0pt][0pt]
        \multicolumn{9}{@{}l@{}}{\textit{Alternative Positional Encodings}} \\
        Zero frame index                    & 16.08 & 0.494 & 0.415 & 16.37 & 0.539 & 0.389 & 0.026 & 0.784 \\
        Native 3D RoPE                      & 14.43 & 0.438 & 0.488 & 16.41 & 0.534 & 0.389 & \bestscore{0.021} & \bestscore{0.596} \\
        Continuous pose encoding            & 16.27 & 0.503 & 0.410 & 16.79 & 0.546 & 0.387 & 0.025 & 0.800 \\
        Quantized pose encoding             & 16.58 & 0.508 & 0.404 & 16.62 & 0.551 & 0.373 & 0.025 & 0.696 \\
        PRoPE (temporal replacement)         & 15.98 & 0.491 & 0.423 & 16.66 & 0.551 & 0.397 & 0.026 & 0.845 \\
        \midrule
        \rowcolor[gray]{0.93}[0pt][0pt]
        \multicolumn{9}{@{}l@{}}{\textit{RankRoPE Design Variants}} \\
        w/o cosine annealing                & 16.77 & 0.514 & \secondscore{0.391} & 16.88 & 0.548 & 0.366 & \secondscore{0.022} & 0.645 \\
        w/ block frequency allocation       & 16.75 & 0.513 & 0.396 & 17.07 & 0.550 & \secondscore{0.364} & 0.023 & \secondscore{0.643} \\
        w/ reset frequency allocation       & \secondscore{16.88} & \bestscore{0.518} & 0.395 & 16.55 & \bestscore{0.555} & 0.378 & 0.023 & 0.686 \\
        w/ quotas $(2,4,4,4,4,4)$            & 16.73 & 0.511 & 0.399 & \secondscore{17.39} & 0.549 & 0.369 & 0.024 & 0.700 \\
        w/ quotas $(4,4,2,4,4,4)$            & 16.64 & 0.509 & 0.401 & 17.29 & 0.549 & 0.370 & 0.023 & 0.685 \\
        \midrule
        RankRoPE (Ours)                     & \bestscore{16.96} & \secondscore{0.516} & \bestscore{0.381} & \bestscore{17.50} & \secondscore{0.554} & \bestscore{0.357} & 0.023 & 0.653 \\
        \bottomrule
    \end{tabular}
    \vspace{-4mm}
\end{table*}

\begin{table}[!t]
    \centering
    \caption{\textbf{Few-step distillation of \name{}-AR.}
    We highlight the \bestscore{best} and \secondscore{second-best} scores in each column.}
    \label{tab:ar_distillation}
    \setlength{\tabcolsep}{6pt}
    \begin{tabular}{@{}l*{5}{c}@{}}
        \toprule
        Stage & Steps & CFG & PSNR$\uparrow$ & SSIM$\uparrow$ & LPIPS$\downarrow$ \\
        \midrule
        AR Fine-Tuning  & 35 & 5 & 17.17 & 0.528 & \secondscore{0.376} \\
        PDD         &  4 & 1 & \bestscore{17.61} & \bestscore{0.543} & 0.382 \\
        PDMD  &  4 & 1 & \secondscore{17.38} & \secondscore{0.536} & \bestscore{0.371} \\
        \bottomrule
    \end{tabular}
    \vspace{-4mm}
\end{table}

\subsubsection{Ablation on RankRoPE Design}
For computational efficiency, all variants in Table~\ref{tab:rankrope_ablation} start from the same Stage~I checkpoint and are trained for 2,000 iterations, then evaluated on sparse views and dense trajectories from DL3DV under a VGGT-$\Omega$ point-cloud prior.
In the upper half of Table~\ref{tab:rankrope_ablation}, we compare RankRoPE against five alternative positional encodings: \emph{Zero frame index}~\cite{framecrafter} sets all temporal RoPE indices to zero; \emph{Native 3D RoPE} retains sequential frame indices; \emph{Continuous pose encoding} substitutes continuous pose coordinates directly into temporal rotary pairs; \emph{Quantized pose encoding} discretizes continuous pose coordinates onto a uniform grid before RoPE; and \emph{PRoPE (temporal replacement)}~\cite{prope} replaces temporal RoPE with projective relative pose encoding.
RankRoPE achieves the highest PSNR and lowest LPIPS on both sparse views and dense trajectories, improving PSNR by 0.88 and 1.13\,dB over \emph{Zero frame index}, respectively.
Although \emph{Native 3D RoPE} yields lower flow warping and cycle errors on dense trajectories, its PSNR drops by 2.53\,dB on sparse views and 1.09\,dB on dense trajectories, showing that flow-based smoothness alone does not capture view fidelity.
As illustrated in Fig.~\ref{fig:continuous_pose_vs_ranks}, \emph{Continuous pose encoding} also causes local distortions along the table leg, whereas RankRoPE preserves smooth geometry across nearby views.

In the lower half of Table~\ref{tab:rankrope_ablation}, we ablate RankRoPE's internal design choices.
First, \emph{w/o cosine annealing} activates RankRoPE abruptly in Stage~II rather than via Eq.~\eqref{eq:annealing_schedule}, reducing sparse and dense PSNR by 0.19 and 0.62\,dB and confirming the need for a smooth phase transition.
Second, recall that cyclic allocation distributes the pretrained high-to-low frequencies $\omega_1,\ldots,\omega_P$ evenly across all six pose components.
We compare it with two alternatives: \emph{w/ block frequency allocation}, which assigns contiguous blocks of $\omega_1,\ldots,\omega_P$ per component (concentrating high frequencies on early axes and low ones on later axes), and \emph{w/ reset frequency allocation}, which restarts every component from $\omega_1$ instead of preserving the pretrained schedule.
Both alternatives worsen LPIPS on sparse and dense targets; although \emph{w/ reset frequency allocation} slightly edges out SSIM, it drops dense PSNR by 0.95\,dB relative to RankRoPE.
Finally, \emph{w/ quotas $(2,4,4,4,4,4)$} and \emph{$(4,4,2,4,4,4)$} shift the reduced two-pair quota from vertical $y$ to horizontal $x$ or $z$, lowering PSNR and raising LPIPS on both target sets and validating our default $(4,2,4,4,4,4)$ allocation.

\subsubsection{Few-Step AR Distillation}
Table~\ref{tab:ar_distillation} compares the three progressive AR stages, namely \emph{AR Fine-Tuning}, \emph{PDD}, and \emph{PDMD}, on the same six-view DL3DV split as Table~\ref{tab:sparse_3dgs_enhancement}, conditioned on VGGT-$\Omega$ point-cloud renderings.
\emph{PDD} compresses sampling from 35 to 4 steps per chunk without CFG; however, we observe blurrier outputs after \emph{PDD}, which inflate pixel-level PSNR to 17.61\,dB and SSIM to 0.543 while degrading perceptual LPIPS from 0.376 to 0.382 due to the perception-distortion tradeoff.
Refining the student with \emph{PDMD} restores sharp visual detail under the same 4-step budget, lowering LPIPS to 0.371 while maintaining strong generation quality at 17.38\,dB PSNR and 0.536 SSIM.

\subsubsection{Effect of the Keep Mask}
\label{sec:keep_mask}
Table~\ref{tab:keep_mask} evaluates the binary keep mask while holding the checkpoint, renderings, and other conditions fixed.
\emph{All-Zero Keep Mask} directly reuses the \emph{VGGT-$\Omega$} row from Table~\ref{tab:geometric_priors}, leaving all target pixels unmarked.
To test how effectively \name responds to accurate preservation cues, we build \emph{Oracle Keep Mask} from each target rendering and its ground truth using the training rule in Sec.~\ref{sec:explicit_rendering_guidance}.
These cues raise PSNR by 2.60\,dB to 20.94\,dB and lower LPIPS from 0.364 to 0.302, consistently improving all metrics.

\begin{table}[!t]
    \centering
    \caption{\textbf{Effect of the keep mask.}
    Oracle keep masks are derived from agreement between the rendered RGB image and ground truth.}
    \label{tab:keep_mask}
    \setlength{\tabcolsep}{14pt}
    \begin{tabular}{@{}l*{3}{c}@{}}
        \toprule
         & PSNR$\uparrow$ & SSIM$\uparrow$ & LPIPS$\downarrow$ \\
        \midrule
        All-Zero Keep Mask & 18.34 & 0.565 & 0.364 \\
        Oracle Keep Mask   & 20.94 & 0.676 & 0.302 \\
        \bottomrule
    \end{tabular}
    \vspace{-2mm}
\end{table}

\begin{table}[!t]
    \centering
    \caption{\textbf{Parameter breakdown.} Counts cover the pretrained DiT backbone and its extensions. Percent increases are relative to the Wan2.1-I2V-14B backbone.}
    \label{tab:denoiser_parameters}
    \small
    \setlength{\tabcolsep}{2pt}
    \begin{tabular}{@{}l*{2}{r}@{}}
        \toprule
        Component & Parameters (B) & Increase \\
        \midrule
        Wan2.1-I2V-14B Backbone & 16.40 & -- \\
        \addlinespace[2pt]
        Backbone Q/K Pl\"ucker Ray Projections & $+0.31$ & 1.92\% \\
        Control Branch & $+0.53$ & 3.25\% \\
        RankRoPE & 0 & 0.00\% \\
        \midrule
        \name & 17.24 & 5.17\% \\
        PDD Output Head & $+0.04$ & 0.25\% \\
        \midrule
        \name{}-AR & 17.28 & 5.42\% \\
        \bottomrule
    \end{tabular}
    \vspace{-4mm}
\end{table}

\subsection{Model Size and Inference Speed}
\label{sec:efficiency}
\subsubsection{Parameter Breakdown}
As broken down in Table~\ref{tab:denoiser_parameters}, the DiT backbone in Wan2.1-I2V-14B contains 16.40 billion parameters.
Each of its 40 blocks uses one $1{,}536\times5{,}120$ projection to condition both queries and keys on Pl\"ucker rays, adding 0.31B parameters across the backbone.
The control branch adds 0.53B, including its own Pl\"ucker ray and residual projections. Together these additions increase the backbone parameter count by 5.17\%. RankRoPE reuses the existing rotary frequencies and adds no learned parameters.
For \name{}-AR, the PDD output head adds a further 0.04B over the original head, bringing the denoiser to 17.28B parameters.

\subsubsection{Autoregressive Inference Speed}
We benchmark 4-step \name{}-AR without CFG on one and eight NVIDIA H20 GPUs ($\mathrm{SP}=8$), generating 80 target frames (ten 8-frame chunks) at $832\times480$ from six reference views.
We deploy inference optimizations covering GPU residency, KV and condition caching, Q/K-RoPE fusion, FP8 quantization, SageAttention~\cite{sageattention}, and a lightweight VAE~\cite{lightvae}.
With these optimizations, generating 80 frames takes 231.4\,s on one H20 GPU and 35.3\,s on eight H20 GPUs.

\section{Conclusion and Limitations}
\label{sec:conclusion}
We presented \textbf{\name}, a versatile video-diffusion world model unifying precise camera control, flexible view organization, and consistent cross-view synthesis.
By encoding each view as an independent frame-wise latent under bidirectional joint attention, \name composes discrete views, continuous trajectories, and hybrid layouts in one pass without unneeded transition frames.
To replace sequential frame bias with 3D spatial structure at zero parameter overhead, RankRoPE maps camera positions and viewing directions into permutation-invariant pose ranks via cyclic allocation and transitions smoothly from native 3D RoPE via cosine annealing.
Furthermore, \name unifies point clouds and 3DGS under a lightweight control branch, pairing unified 3D rendering guidance with Pl\"ucker rays and camera-only training to align observed geometry while preserving generative priors across unobserved and corrupted regions.
Finally, windowed AR fine-tuning with PDD and PDMD distillation adapts \name into a 4-step streaming variant, \name{}-AR.

Experiments on Orbia, WorldExam Scene Revisit, DL3DV, and Mip-NeRF~360 validate these capabilities.
\name exhibits accurate camera control and persistent spatial memory during single-image exploration and revisits, while reconciling arbitrary view composition with order-invariant temporal smoothness across sparse views and continuous trajectories.
It also operates reliably without 3D priors and gains consistently from diverse point-cloud and 3DGS priors across observation densities, while ablations confirm RankRoPE, keep-mask guidance, and few-step AR distillation.

\noindent\textbf{Limitations.}
\label{sec:limitations}
Despite its versatility, \name has several limitations.
First, it targets static 3D scenes without modeling dynamic object motion or physical interactions.
Second, severe camera-pose errors from upstream 3D reconstruction can still degrade target alignment.
Finally, removing temporal VAE compression multiplies latent tokens relative to temporally compressed video models; generating 80 frames thus takes 35.3\,s on eight H20 GPUs rather than real-time speed, reflecting a trade-off between compositional flexibility and throughput.
Extending pose-ranked modeling to dynamic 4D worlds and accelerating inference remain promising directions.

\bibliographystyle{IEEEtran}
\bibliography{references}

\begin{thebibliography}{100}
\providecommand{\url}[1]{#1}
\csname url@samestyle\endcsname
\providecommand{\newblock}{\relax}
\providecommand{\bibinfo}[2]{#2}
\providecommand{\BIBentrySTDinterwordspacing}{\spaceskip=0pt\relax}
\providecommand{\BIBentryALTinterwordstretchfactor}{4}
\providecommand{\BIBentryALTinterwordspacing}{\spaceskip=\fontdimen2\font plus
\BIBentryALTinterwordstretchfactor\fontdimen3\font minus \fontdimen4\font\relax}
\providecommand{\BIBforeignlanguage}[2]{{%
\expandafter\ifx\csname l@#1\endcsname\relax
\typeout{** WARNING: IEEEtran.bst: No hyphenation pattern has been}%
\typeout{** loaded for the language `#1'. Using the pattern for}%
\typeout{** the default language instead.}%
\else
\language=\csname l@#1\endcsname
\fi
#2}}
\providecommand{\BIBdecl}{\relax}
\BIBdecl

\bibitem{seva}
J.~Zhou, H.~Gao, V.~Voleti, A.~Vasishta, C.-H. Yao, M.~Boss, P.~Torr, C.~Rupprecht, and V.~Jampani, ``{Stable Virtual Camera: Generative View Synthesis with Diffusion Models},'' in \emph{2025 IEEE/CVF International Conference on Computer Vision (ICCV)}.\hskip 1em plus 0.5em minus 0.4em\relax IEEE, 2025, pp. 12\,405--12\,414.

\bibitem{framecrafter}
Q.~Wu, K.~Vuong, M.~Jeon, S.~Narasimhan, and D.~Ramanan, ``{FrameCrafter: Novel View Synthesis as Video Completion},'' in \emph{European Conference on Computer Vision}.\hskip 1em plus 0.5em minus 0.4em\relax Springer, 2026, pp. 73--91.

\bibitem{anyrecon}
Y.~Chen, R.~Jin, T.~Yang, M.~Yang, X.~Cai, Y.~Luo, M.~Yu, L.~Xu, S.~Guo, and T.~Xue, ``{AnyRecon: Arbitrary-View 3D Reconstruction with Video Diffusion Model},'' in \emph{Proceedings of the SIGGRAPH Asia 2026 Conference Papers}, 2026, pp. 1--11.

\bibitem{gen3c}
X.~Ren, T.~Shen, J.~Huang, H.~Ling, Y.~Lu, M.~Nimier-David, T.~M{\"u}ller, A.~Keller, S.~Fidler, and J.~Gao, ``{Gen3C: 3D-Informed World-Consistent Video Generation with Precise Camera Control},'' in \emph{2025 IEEE/CVF Conference on Computer Vision and Pattern Recognition (CVPR)}.\hskip 1em plus 0.5em minus 0.4em\relax IEEE, 2025, pp. 6121--6132.

\bibitem{trajectorycrafter}
M.~Yu, W.~Hu, J.~Xing, and Y.~Shan, ``{TrajectoryCrafter: Redirecting Camera Trajectory for Monocular Videos via Diffusion Models},'' in \emph{2025 IEEE/CVF International Conference on Computer Vision (ICCV)}.\hskip 1em plus 0.5em minus 0.4em\relax IEEE, 2025, pp. 100--111.

\bibitem{neoverse}
Y.~Yang, L.~Fan, Z.~Shi, J.~Peng, F.~Wang, and Z.~Zhang, ``{NeoVerse: Enhancing 4D World Model with in-the-wild Monocular Videos},'' \emph{arXiv preprint arXiv:2601.00393}, 2026.

\bibitem{lyra2}
T.~Shen, S.~Bahmani, K.~He, S.~Grama~Srinivasan, T.~Cao, J.~Ren, R.~Li, Z.~Wang, N.~Sharp, Z.~Gojcic \emph{et~al.}, ``{Lyra 2.0: Explorable Generative 3D Worlds},'' in \emph{Proceedings of the SIGGRAPH Asia 2026 Conference Papers}, 2026, pp. 1--12.

\bibitem{artifixer}
R.~De~Lutio, T.~Fischer, Y.-Y. Chang, Y.~Zhang, Z.~Wu, X.~Ren, T.~Shen, K.~Tothova, Z.~Gojcic, and H.~Turki, ``{ArtiFixer: Enhancing and Extending 3D Reconstruction with Auto-Regressive Diffusion Models},'' in \emph{SIGGRAPH}, 2026.

\bibitem{fixanything}
K.~Vuong, D.~Ramanan, and S.~Narasimhan, ``{FixAnything: 3D-Consistent Rendering Refinement via Video Generative Priors},'' in \emph{European Conference on Computer Vision}.\hskip 1em plus 0.5em minus 0.4em\relax Springer, 2026, pp. 61--78.

\bibitem{hunyuanvideo}
W.~Kong, Q.~Tian, Z.~Zhang, R.~Min, Z.~Dai, J.~Zhou, J.~Xiong, X.~Li, B.~Wu, J.~Zhang \emph{et~al.}, ``{HunyuanVideo: A Systematic Framework For Large Video Generative Models},'' \emph{arXiv preprint arXiv:2412.03603}, 2024.

\bibitem{ltx}
Y.~HaCohen, N.~Chiprut, B.~Brazowski, D.~Shalem, D.~Moshe, E.~Richardson, E.~Levin, G.~Shiran, N.~Zabari, O.~Gordon \emph{et~al.}, ``{LTX-Video: Realtime Video Latent Diffusion},'' \emph{arXiv preprint arXiv:2501.00103}, 2024.

\bibitem{cogvideox}
Z.~Yang, J.~Teng, W.~Zheng, M.~Ding, S.~Huang, J.~Xu, Y.~Yang, W.~Hong, X.~Zhang, G.~Feng \emph{et~al.}, ``{CogVideoX: Text-to-Video Diffusion Models with An Expert Transformer},'' in \emph{International Conference on Learning Representations}, vol. 2025, 2025, pp. 83\,048--83\,077.

\bibitem{wan}
{Wan Team}, A.~Wang, B.~Ai, B.~Wen, C.~Mao, C.-W. Xie, D.~Chen, F.~Yu, H.~Zhao, J.~Yang \emph{et~al.}, ``{Wan: Open and Advanced Large-Scale Video Generative Models},'' \emph{arXiv preprint arXiv:2503.20314}, 2025.

\bibitem{roformer}
J.~Su, M.~Ahmed, Y.~Lu, S.~Pan, W.~Bo, and Y.~Liu, ``{RoFormer: Enhanced Transformer with Rotary Position Embedding},'' \emph{Neurocomputing}, vol. 568, p. 127063, 2024.

\bibitem{colmap}
J.~L. Schonberger and J.-M. Frahm, ``{Structure-From-Motion Revisited},'' in \emph{Proceedings of the IEEE Conference on Computer Vision and Pattern Recognition}, 2016, pp. 4104--4113.

\bibitem{vggtomega}
J.~Wang, M.~Chen, S.~Zhang, N.~Karaev, J.~Sch{\"o}nberger, P.~Labatut, P.~Bojanowski, D.~Novotny, A.~Vedaldi, and C.~Rupprecht, ``{VGGT-$\Omega$},'' \emph{arXiv preprint arXiv:2605.15195}, 2026.

\bibitem{gaussian_splatting}
B.~Kerbl, G.~Kopanas, T.~Leimk{\"u}hler, and G.~Drettakis, ``{3D Gaussian Splatting for Real-Time Radiance Field Rendering},'' \emph{ACM Trans. Graph.}, vol.~42, no.~4, pp. 139:1--139:14, 2023.

\bibitem{splatanything}
H.~Yu, Z.~Wang, Y.~Hu, Y.~Gong, J.~Wu, X.~Zhou, H.~Bao, T.~Wang, C.~Guo, and S.~Peng, ``{SplatAnything: Gaussian Spacing Normalization for Feed-forward 3DGS across Arbitrary Scenes},'' \emph{arXiv preprint arXiv:2611.08264}, 2026.

\bibitem{rayzer}
H.~Jiang, H.~Tan, P.~Wang, H.~Jin, Y.~Zhao, S.~Bi, K.~Zhang, F.~Luan, K.~Sunkavalli, Q.~Huang \emph{et~al.}, ``{Rayzer: a Self-Supervised Large View Synthesis Model},'' in \emph{2025 IEEE/CVF International Conference on Computer Vision (ICCV)}.\hskip 1em plus 0.5em minus 0.4em\relax IEEE, 2025, pp. 4918--4929.

\bibitem{lagernvs}
S.~Szymanowicz, M.~Chen, J.~Wang, C.~Rupprecht, and A.~Vedaldi, ``{LagerNVS: Latent Geometry for Fully Neural Real-time Novel View Synthesis},'' in \emph{Proceedings of the IEEE/CVF Conference on Computer Vision and Pattern Recognition}, 2026, pp. 15\,443--15\,453.

\bibitem{mvgenmaster}
C.~Cao, C.~Yu, S.~Liu, F.~Wang, X.~Xue, and Y.~Fu, ``{MVGenMaster: Scaling Multi-View Generation from Any Image via 3D Priors Enhanced Diffusion Model},'' in \emph{2025 IEEE/CVF Conference on Computer Vision and Pattern Recognition (CVPR)}.\hskip 1em plus 0.5em minus 0.4em\relax IEEE, 2025, pp. 6045--6056.

\bibitem{edit}
J.~Wang, C.~Lin, L.~Sun, Z.~Cao, Y.~Yin, L.~Nie, Z.~Yuan, X.~Chu, Y.~Wei, K.~Liao \emph{et~al.}, ``{Edit in 2D, Verify in 3D: Reinforcement Learning for Multi-view Consistent Scene Editing},'' in \emph{European Conference on Computer Vision}.\hskip 1em plus 0.5em minus 0.4em\relax Springer, 2026, pp. 260--278.

\bibitem{inspatioworldfm}
{InSpatio Team}, D.~Shen, G.~Zhang, H.~Liu, H.~Ji, J.~Liu, J.~Guo, N.~Wang, S.~Pan, W.~Pan \emph{et~al.}, ``{InSpatio-WorldFM: An Open-Source Real-Time Generative Frame Model},'' \emph{arXiv preprint arXiv:2603.11911}, 2026.

\bibitem{4dgen}
Y.~Yin, D.~Xu, Z.~Wang, Y.~Zhao, and Y.~Wei, ``{4DGen: Grounded 4D Content Generation with Spatial-temporal Consistency},'' \emph{arXiv preprint arXiv:2312.17225}, 2023.

\bibitem{fantasyworld}
Y.~Dai, F.~Jiang, C.~Wang, M.~Xu, and Y.~Qi, ``{FantasyWorld: Geometry-Consistent World Modeling via Unified Video and 3D Prediction},'' in \emph{International Conference on Learning Representations}, vol. 2026, 2026, pp. 103\,603--103\,622.

\bibitem{inspatio}
{InSpatio Team}, D.~Shen, G.~Zhang, H.~Liu, H.~Ji, H.~Bao, H.~Zhai, J.~Liu, J.~Guo, N.~Wang \emph{et~al.}, ``{InSpatio-World: A Real-Time 4D World Simulator via Spatiotemporal Autoregressive Modeling},'' \emph{arXiv preprint arXiv:2604.07209}, 2026.

\bibitem{stateflow}
Y.~Yin, Z.~Li, L.~Deng, H.~Li, S.~Zhao, J.~Liu, W.~Huang, M.~Wang, T.~Fu, Y.~Wang \emph{et~al.}, ``{StateFlow: Building, Evolving, and Accessing 3D World States for Previsualization},'' \emph{arXiv preprint arXiv:2608.12314}, 2026.

\bibitem{stereoworld}
K.~Xing, L.~Li, Y.~Yin, H.~Liang, G.~Luo, C.~Fang, J.~Wang, K.~N. Plataniotis, X.~Jin, Y.~Zhao \emph{et~al.}, ``{StereoWorld: Geometry-Aware Monocular-to-Stereo Video Generation},'' in \emph{Proceedings of the IEEE/CVF Conference on Computer Vision and Pattern Recognition}, 2026, pp. 40\,245--40\,255.

\bibitem{diffusion4d}
H.~Liang, Y.~Yin, D.~Xu, H.~Liang, Z.~Wang, K.~N. Plataniotis, Y.~Zhao, and Y.~Wei, ``{Diffusion4D: Fast Spatial-temporal Consistent 4D Generation via Video Diffusion Models},'' \emph{arXiv preprint arXiv:2405.16645}, 2024.

\bibitem{worldcrafter}
W.~Yu, K.~Liu, W.~Hu, S.~Yuan, C.~Feng, H.~Zhou, Y.~Huang, Y.~Wang, W.~Zhao, Y.~Luo \emph{et~al.}, ``{WorldCrafter: Consistent Video World Model with Implicit 3D-aware Memory},'' \emph{arXiv preprint arXiv:2609.24984}, 2026.

\bibitem{wonder}
J.~Xu, H.~Jiang, Z.~Shu, K.~Sunkavalli, V.~M. Patel, and Y.~Mei, ``{Wonder: Video World Model Done Better},'' \emph{arXiv preprint arXiv:2607.26037}, 2026.

\bibitem{matrix3d}
Z.~Yang, W.~Ge, Y.~Li, J.~Chen, H.~Li, M.~An, F.~Kang, H.~Xue, B.~Xu, Y.~Yin \emph{et~al.}, ``{Matrix-3D: Omnidirectional Explorable 3D World Generation},'' \emph{arXiv preprint arXiv:2508.08086}, 2025.

\bibitem{roge}
X.~Lang, Z.~Kang, Z.~Huang, and N.~Wang, ``{RoGe: Novel View Synthesis via End-to-End Implicit Reconstruction and Generation},'' \emph{arXiv preprint arXiv:2609.02847}, 2026.

\bibitem{motionctrl}
Z.~Wang, Z.~Yuan, X.~Wang, Y.~Li, T.~Chen, M.~Xia, P.~Luo, and Y.~Shan, ``{MotionCtrl: A Unified and Flexible Motion Controller for Video Generation},'' in \emph{ACM SIGGRAPH 2024 Conference Papers}, 2024, pp. 1--11.

\bibitem{recammaster}
J.~Bai, M.~Xia, X.~Fu, X.~Wang, L.~Mu, J.~Cao, Z.~Liu, H.~Hu, X.~Bai, P.~Wan \emph{et~al.}, ``{ReCamMaster: Camera-Controlled Generative Rendering from a Single Video},'' in \emph{IEEE/CVF International Conference on Computer Vision (ICCV)}.\hskip 1em plus 0.5em minus 0.4em\relax IEEE, 2025, pp. 14\,834--14\,844.

\bibitem{wonderland}
H.~Liang, J.~Cao, V.~Goel, G.~Qian, S.~Korolev, D.~Terzopoulos, K.~N. Plataniotis, S.~Tulyakov, and J.~Ren, ``{Wonderland: Navigating 3D Scenes From a Single Image},'' in \emph{2025 IEEE/CVF Conference on Computer Vision and Pattern Recognition (CVPR)}.\hskip 1em plus 0.5em minus 0.4em\relax IEEE, 2025, pp. 798--810.

\bibitem{cameractrl}
H.~He, Y.~Xu, Y.~Guo, G.~Wetzstein, B.~Dai, H.~Li, and C.~Yang, ``{CameraCtrl: Enabling Camera Control for Text-to-Video Generation},'' \emph{arXiv preprint arXiv:2404.02101}, 2024.

\bibitem{panoworld}
Y.~Yin, H.~Guo, F.~Liu, M.~Wang, H.~Liang, E.~Li, Y.~Wang, X.~Jin, Y.~Zhao, and Y.~Wei, ``{PanoWorld-X: Generating Explorable Panoramic Worlds via Sphere-Aware Video Diffusion},'' \emph{arXiv preprint arXiv:2509.24997}, 2025.

\bibitem{prope}
R.~Li, B.~Yi, J.~Liu, H.~Gao, Y.~Ma, and A.~Kanazawa, ``{Cameras as Relative Positional Encoding},'' \emph{Advances in Neural Information Processing Systems}, vol.~38, pp. 15\,984--16\,009, 2025.

\bibitem{worldplay}
W.~Sun, H.~Zhang, H.~Wang, J.~Wu, Z.~Wang, Z.~Wang, Y.~Wang, J.~Zhang, T.~Wang, and C.~Guo, ``{WorldPlay: Towards Long-Term Geometric Consistency for Real-Time Interactive World Modeling},'' \emph{arXiv preprint arXiv:2512.14614}, 2025.

\bibitem{dreamxworld}
{DreamX Team}, Y.~Bai, R.~Chen, X.~Chu, R.~Dang, H.~Dou, B.~Gao, Q.~Gu, S.~Hong, J.~Lei \emph{et~al.}, ``{DreamX-World 1.0: A General-Purpose Interactive World Model},'' \emph{arXiv preprint arXiv:2606.16993}, 2026.

\bibitem{matrixgame35}
R.~Qian, Z.~Wang, J.~Zhang, K.~Zou, W.~Yu, J.~Li, Z.~Liu, Y.~Li, F.~Kang, K.~Huang \emph{et~al.}, ``{Matrix-Game 3.5: Enhancing Real-Time Streaming Interactive World Models with Patch Memory},'' \emph{arXiv preprint arXiv:2608.29910}, 2026.

\bibitem{rerope}
C.~Li, Y.~Yang, J.~Shao, H.~Zhou, K.~Schwarz, and Y.~Liao, ``{ReRoPE: Repurposing RoPE for Relative Camera Control},'' \emph{arXiv preprint arXiv:2602.08068}, 2026.

\bibitem{scope}
M.~Yin, J.~Lu, W.~Hu, W.~Zhao, Y.~Shan, and K.~Han, ``{SCoPE: Sightline-Coordinate Positional Encoding for Video Diffusion Transformers},'' \emph{arXiv preprint arXiv:2606.27345}, 2026.

\bibitem{viewcrafter}
W.~Yu, J.~Xing, L.~Yuan, W.~Hu, X.~Li, Z.~Huang, X.~Gao, T.-T. Wong, Y.~Shan, and Y.~Tian, ``{ViewCrafter: Taming Video Diffusion Models for High-fidelity Novel View Synthesis},'' \emph{IEEE Transactions on Pattern Analysis and Machine Intelligence}, 2025.

\bibitem{voyager}
T.~Huang, W.~Zheng, T.~Wang, Y.~Liu, Z.~Wang, J.~Wu, J.~Jiang, H.~Li, R.~Lau, W.~Zuo \emph{et~al.}, ``{Voyager: Long-Range and World-Consistent Video Diffusion for Explorable 3D Scene Generation},'' \emph{ACM Transactions on Graphics (TOG)}, vol.~44, no.~6, pp. 1--15, 2025.

\bibitem{worldstereo}
Y.~Zhang, C.~Cao, T.~Wang, X.~Zuo, J.~Wu, J.~Zhu, and C.~Guo, ``{WorldStereo: Bridging Camera-Guided Video Generation and Scene Reconstruction via 3D Geometric Memories},'' \emph{arXiv preprint arXiv:2603.02049}, 2026.

\bibitem{worldexpand}
Y.~Yin, C.~Cao, X.~Zuo, Y.~Gong, P.~Wang, J.~Wu, Z.~Wang, Y.~Zhao, T.~Wang, Y.~Wei \emph{et~al.}, ``{WorldExpand: Building Coherent 3D Worlds via Sparse Joint Panoramic Expansion},'' \emph{arXiv preprint arXiv:2611.34810}, 2026.

\bibitem{uni3c}
C.~Cao, J.~Zhou, S.~Li, J.~Liang, C.~Yu, F.~Wang, X.~Xue, and Y.~Fu, ``{Uni3C: Unifying Precisely 3D-Enhanced Camera and Human Motion Controls for Video Generation},'' in \emph{Proceedings of the SIGGRAPH Asia 2025 Conference Papers}, 2025, pp. 1--12.

\bibitem{difix}
J.~Z. Wu, Y.~Zhang, H.~Turki, X.~Ren, J.~Gao, M.~Z. Shou, S.~Fidler, Z.~Gojcic, and H.~Ling, ``{Difix3D+: Improving 3D Reconstructions with Single-Step Diffusion Models},'' in \emph{2025 IEEE/CVF Conference on Computer Vision and Pattern Recognition (CVPR)}.\hskip 1em plus 0.5em minus 0.4em\relax IEEE, 2025, pp. 26\,024--26\,035.

\bibitem{genfusion}
S.~Wu, C.~Xu, B.~Huang, A.~Geiger, and A.~Chen, ``{GenFusion: Closing the Loop between Reconstruction and Generation via Videos},'' in \emph{2025 IEEE/CVF Conference on Computer Vision and Pattern Recognition (CVPR)}.\hskip 1em plus 0.5em minus 0.4em\relax IEEE, 2025, pp. 6078--6088.

\bibitem{gsfixer}
X.~Yin, Q.~Zhang, J.~Chang, Y.~Feng, Q.~Fan, X.~Yang, C.-M. Pun, H.~Zhang, and X.~Cun, ``{GSFixer: Improving 3D Gaussian Splatting with Reference-Guided Video Diffusion Priors},'' \emph{arXiv preprint arXiv:2508.09667}, 2025.

\bibitem{artifactworld}
X.~Wang, Y.~Shi, and Z.~Wu, ``{ArtifactWorld: Scaling 3D Gaussian Splatting Artifact Restoration via Video Generation Models},'' in \emph{Proceedings of the 34th ACM International Conference on Multimedia}, 2026, pp. 10\,710--10\,719.

\bibitem{opensora}
Z.~Zheng, X.~Peng, T.~Yang, C.~Shen, S.~Li, H.~Liu, Y.~Zhou, T.~Li, and Y.~You, ``{Open-Sora: Democratizing Efficient Video Production for All},'' \emph{arXiv preprint arXiv:2412.20404}, 2024.

\bibitem{step}
G.~Ma, H.~Huang, K.~Yan, L.~Chen, N.~Duan, S.~Yin, C.~Wan, R.~Ming, X.~Song, X.~Chen \emph{et~al.}, ``{Step-Video-T2V Technical Report: The Practice, Challenges, and Future of Video Foundation Model},'' \emph{arXiv preprint arXiv:2502.10248}, 2025.

\bibitem{flowmathching}
Y.~Lipman, R.~T. Chen, H.~Ben-Hamu, M.~Nickel, and M.~Le, ``{Flow Matching for Generative Modeling},'' \emph{arXiv preprint arXiv:2210.02747}, 2022.

\bibitem{splatam}
N.~Keetha, J.~Karhade, K.~M. Jatavallabhula, G.~Yang, S.~Scherer, D.~Ramanan, and J.~Luiten, ``{SplaTAM: Splat, Track \& Map 3D Gaussians for Dense RGB-D SLAM},'' in \emph{2024 IEEE/CVF Conference on Computer Vision and Pattern Recognition (CVPR)}.\hskip 1em plus 0.5em minus 0.4em\relax IEEE, 2024, pp. 21\,357--21\,366.

\bibitem{controlnet}
L.~Zhang, A.~Rao, and M.~Agrawala, ``{Adding Conditional Control to Text-to-Image Diffusion Models},'' in \emph{2023 IEEE/CVF International Conference on Computer Vision (ICCV)}.\hskip 1em plus 0.5em minus 0.4em\relax IEEE, 2023, pp. 3813--3824.

\bibitem{vace}
Z.~Jiang, Z.~Han, C.~Mao, J.~Zhang, Y.~Pan, and Y.~Liu, ``{VACE: All-in-One Video Creation and Editing},'' in \emph{2025 IEEE/CVF International Conference on Computer Vision (ICCV)}.\hskip 1em plus 0.5em minus 0.4em\relax IEEE, 2025, pp. 17\,191--17\,202.

\bibitem{layeranimate}
Y.~Yang, L.~Fan, Z.~Lin, F.~Wang, and Z.~Zhang, ``{LayerAnimate: Layer-level Control for Animation},'' in \emph{2025 IEEE/CVF International Conference on Computer Vision (ICCV)}.\hskip 1em plus 0.5em minus 0.4em\relax IEEE, 2025, pp. 10\,865--10\,874.

\bibitem{opencv}
G.~Bradski, ``{The OpenCV Library},'' \emph{Dr. Dobb's Journal of Software Tools}, 2000.

\bibitem{tartanair}
W.~Wang, D.~Zhu, X.~Wang, Y.~Hu, Y.~Qiu, C.~Wang, Y.~Hu, A.~Kapoor, and S.~Scherer, ``{TartanAir: A Dataset to Push the Limits of Visual SLAM},'' in \emph{2020 IEEE/RSJ International Conference on Intelligent Robots and Systems (IROS)}.\hskip 1em plus 0.5em minus 0.4em\relax IEEE, 2020, pp. 4909--4916.

\bibitem{tartanground}
M.~Patel, F.~Yang, Y.~Qiu, C.~Cadena, S.~Scherer, M.~Hutter, and W.~Wang, ``{TartanGround: A Large-Scale Dataset for Ground Robot Perception and Navigation},'' in \emph{2025 IEEE/RSJ International Conference on Intelligent Robots and Systems (IROS)}.\hskip 1em plus 0.5em minus 0.4em\relax IEEE, 2025, pp. 20\,524--20\,531.

\bibitem{scenescript}
A.~Avetisyan, C.~Xie, H.~Howard-Jenkins, T.-Y. Yang, S.~Aroudj, S.~Patra, F.~Zhang, D.~Frost, L.~Holland, C.~Orme \emph{et~al.}, ``{SceneScript: Reconstructing Scenes With An Autoregressive Structured Language Model},'' in \emph{European Conference on Computer Vision}.\hskip 1em plus 0.5em minus 0.4em\relax Springer, 2024, pp. 247--263.

\bibitem{deepmvs}
P.-H. Huang, K.~Matzen, J.~Kopf, N.~Ahuja, and J.-B. Huang, ``{DeepMVS: Learning Multi-view Stereopsis},'' in \emph{2018 IEEE/CVF Conference on Computer Vision and Pattern Recognition}.\hskip 1em plus 0.5em minus 0.4em\relax IEEE, 2018, pp. 2821--2830.

\bibitem{dl3dv}
L.~Ling, Y.~Sheng, Z.~Tu, W.~Zhao, C.~Xin, K.~Wan, L.~Yu, Q.~Guo, Z.~Yu, Y.~Lu \emph{et~al.}, ``{DL3DV-10K: A Large-Scale Scene Dataset for Deep Learning-based 3D Vision},'' in \emph{2024 IEEE/CVF Conference on Computer Vision and Pattern Recognition (CVPR)}.\hskip 1em plus 0.5em minus 0.4em\relax IEEE, 2024, pp. 22\,160--22\,169.

\bibitem{scannet++}
C.~Yeshwanth, Y.-C. Liu, M.~Nie{\ss}ner, and A.~Dai, ``{ScanNet++: A High-Fidelity Dataset of 3D Indoor Scenes},'' in \emph{2023 IEEE/CVF International Conference on Computer Vision (ICCV)}.\hskip 1em plus 0.5em minus 0.4em\relax IEEE, 2023, pp. 12--22.

\bibitem{arkitscenes}
G.~Baruch, Z.~Chen, A.~Dehghan, T.~Dimry, Y.~Feigin, P.~Fu, T.~Gebauer, B.~Joffe, D.~Kurz, A.~Schwartz \emph{et~al.}, ``{ARKitScenes: A Diverse Real-World Dataset For 3D Indoor Scene Understanding Using Mobile RGB-D Data},'' \emph{arXiv preprint arXiv:2111.08897}, 2021.

\bibitem{wildrgbd}
H.~Xia, Y.~Fu, S.~Liu, and X.~Wang, ``{RGBD Objects in the Wild: Scaling Real-World 3D Object Learning from RGB-D Videos},'' in \emph{2024 IEEE/CVF Conference on Computer Vision and Pattern Recognition (CVPR)}.\hskip 1em plus 0.5em minus 0.4em\relax IEEE, 2024, pp. 22\,378--22\,389.

\bibitem{omniobject3d}
T.~Wu, J.~Zhang, X.~Fu, Y.~Wang, J.~Ren, L.~Pan, W.~Wu, L.~Yang, J.~Wang, C.~Qian \emph{et~al.}, ``{OmniObject3D: Large-Vocabulary 3D Object Dataset for Realistic Perception, Reconstruction and Generation},'' in \emph{2023 IEEE/CVF Conference on Computer Vision and Pattern Recognition (CVPR)}.\hskip 1em plus 0.5em minus 0.4em\relax IEEE, 2023, pp. 803--814.

\bibitem{cfg}
J.~Ho and T.~Salimans, ``{Classifier-Free Diffusion Guidance},'' \emph{arXiv preprint arXiv:2207.12598}, 2022.

\bibitem{pdd}
N.~Shaul, C.~Liu, A.~Vahdat, and J.~Berner, ``{Parallel Decoding Distillation for Fast Image and Video Generation},'' \emph{arXiv preprint arXiv:2607.26004}, 2026.

\bibitem{pdmd}
Z.~Wang, J.~Yuan, A.~Wang, H.~Yang, C.~Zhang, S.~Yuan, X.~Huang, B.~Liu, Y.~Wang, Y.~Yang \emph{et~al.}, ``{PDMD: Projected Distribution Matching Distillation for Video Diffusion Models},'' \emph{arXiv preprint arXiv:2609.35768}, 2026.

\bibitem{selfforcing}
X.~Huang, Z.~Li, G.~He, M.~Zhou, and E.~Shechtman, ``{Self Forcing: Bridging the Train-Test Gap in Autoregressive Video Diffusion},'' \emph{Advances in Neural Information Processing Systems}, vol.~38, pp. 167\,283--167\,308, 2025.

\bibitem{zero}
S.~Rajbhandari, J.~Rasley, O.~Ruwase, and Y.~He, ``{ZeRO: Memory optimizations Toward Training Trillion Parameter Models},'' in \emph{SC20: international conference for high performance computing, networking, storage and analysis}.\hskip 1em plus 0.5em minus 0.4em\relax IEEE, 2020, pp. 1--16.

\bibitem{adamw}
I.~Loshchilov and F.~Hutter, ``{Decoupled Weight Decay Regularization},'' \emph{arXiv preprint arXiv:1711.05101}, 2017.

\bibitem{orbia}
D.~Lu, G.~Fang, H.~Lim, Y.~Wu, Y.~Wang, H.~Chen, S.~Qian, Y.~Liao, W.~Chow, L.~Kong \emph{et~al.}, ``{Orbia: Do Generated Videos Form a Consistent 3D World?}'' \emph{arXiv preprint arXiv:2610.20693}, 2026.

\bibitem{happyoyster}
\BIBentryALTinterwordspacing
{Alibaba Token Hub}, ``{HappyOyster},'' 2026. [Online]. Available: \url{https://www.happyoyster.com/}
\BIBentrySTDinterwordspacing

\bibitem{genie3}
\BIBentryALTinterwordspacing
J.~Parker-Holder and S.~Fruchter, ``{Genie 3: A New Frontier for World Models},'' Google DeepMind Blog, 2025. [Online]. Available: \url{https://deepmind.google/blog/genie-3-a-new-frontier-for-world-models/}
\BIBentrySTDinterwordspacing

\bibitem{atlas}
K.~Park, J.~Johnson, B.~Mildenhall, P.~Bhamidipati, J.~Bunk, M.~Chen, Z.~Chen, J.-H. Cheng, K.~Desai, M.~E. Banani \emph{et~al.}, ``{Atlas: Autoregressive View Synthesis from Reconstruction to Generation},'' \emph{arXiv preprint arXiv:2612.12474}, 2026.

\bibitem{lingbotworldv2}
Z.~Gao, Q.~Wang, J.~Zhu, J.~Chen, Z.~Liu, Q.~Bai, J.~Wang, Y.~Yuan, H.~Wang, Y.~Lu \emph{et~al.}, ``{Infinite Worlds with Versatile Interactions},'' \emph{arXiv preprint arXiv:2607.07534}, 2026.

\bibitem{alayaworld}
{AlayaWorld Team}, K.~Zhang, C.~Li, Y.~Zhan, Y.~Ge, Y.~Yin, J.~Tan, K.~He, L.~Fan, M.~Zhai \emph{et~al.}, ``{AlayaWorld: Interactive Long-Horizon World Modeling -- Full Technical Report},'' \emph{arXiv preprint arXiv:2607.18367}, 2026.

\bibitem{echowm}
S.~Zhang, Y.~Li, J.~Zhuang, W.~Jin, H.~Wang, X.~Lu, Y.~Sun, S.~Zhang, H.~Li, X.~Ma \emph{et~al.}, ``{EchoWM: Open and Enterable Omnimodal World Models},'' \emph{arXiv preprint arXiv:2608.23189}, 2026.

\bibitem{alayaevoke}
Y.~Yin, G.~Wang, Y.~Zhan, C.~Li, K.~Zhang, and F.~Zhao, ``{Alaya-EVOKE: From Linear-Scaling Supervision to Endless World},'' \emph{arXiv preprint arXiv:2608.13546}, 2026.

\bibitem{anyflow2}
Y.~Gu, G.~Fang, Y.~Song, J.~Wu, L.~Chen, J.~Xin, Y.~Jiang, G.~Zhan, L.~Lu, J.~Chen \emph{et~al.}, ``{AnyFlow 2.0: Large-Scale Video Diffusion Distillation with Distributional Trajectory Regression},'' \emph{arXiv preprint arXiv:2612.05524}, 2026.

\bibitem{solarwm}
J.~Huang, G.~Fang, S.~Qian, X.~Kong, Z.~Zhao, W.~Huang, Y.~Du, Z.~Zhang, J.~Cui, Y.~Gu \emph{et~al.}, ``{SolarWM: Open Data and Scalable Training for Long-Horizon Video World Models},'' \emph{arXiv preprint arXiv:2609.02886}, 2026.

\bibitem{worldexam}
Y.~Yang, S.~Shang, J.~Wang, Z.~Zhou, L.~Tan, J.~Zeng, R.~Li, J.~Li, Y.~Liu, X.~Yang \emph{et~al.}, ``{WorldExam: Benchmarking World Models from Apparent Appearance to Inherent Reactivity},'' \emph{arXiv preprint arXiv:2608.02603}, 2026.

\bibitem{mipnerf360}
J.~T. Barron, B.~Mildenhall, D.~Verbin, P.~P. Srinivasan, and P.~Hedman, ``{Mip-NeRF 360: Unbounded Anti-Aliased Neural Radiance Fields},'' in \emph{IEEE/CVF Conference on Computer Vision and Pattern Recognition (CVPR)}.\hskip 1em plus 0.5em minus 0.4em\relax IEEE, 2022, pp. 5460--5469.

\bibitem{fsgs}
Z.~Zhu, Z.~Fan, Y.~Jiang, and Z.~Wang, ``{FSGS: Real-Time Few-Shot View Synthesis using Gaussian Splatting},'' in \emph{European Conference on Computer Vision}.\hskip 1em plus 0.5em minus 0.4em\relax Springer, 2024, pp. 145--163.

\bibitem{reconfusion}
R.~Wu, B.~Mildenhall, P.~Henzler, K.~Park, R.~Gao, D.~Watson, P.~P. Srinivasan, D.~Verbin, J.~T. Barron, B.~Poole \emph{et~al.}, ``{ReconFusion: 3D Reconstruction with Diffusion Priors},'' in \emph{Proceedings of the IEEE/CVF Conference on Computer Vision and Pattern Recognition}, 2024, pp. 21\,551--21\,561.

\bibitem{consistent}
H.-Y. Tseng, Q.~Li, C.~Kim, S.~Alsisan, J.-B. Huang, and J.~Kopf, ``{Consistent View Synthesis with Pose-Guided Diffusion Models},'' in \emph{2023 IEEE/CVF Conference on Computer Vision and Pattern Recognition (CVPR)}.\hskip 1em plus 0.5em minus 0.4em\relax IEEE, 2023, pp. 16\,773--16\,783.

\bibitem{gsplat}
V.~Ye, R.~Li, J.~Kerr, M.~Turkulainen, B.~Yi, Z.~Pan, O.~Seiskari, J.~Ye, J.~Hu, M.~Tancik \emph{et~al.}, ``{gsplat: An Open-Source Library for Gaussian Splatting},'' \emph{Journal of Machine Learning Research}, vol.~26, no.~34, pp. 1--17, 2025.

\bibitem{sageattention}
J.~Zhang, J.~Wei, P.~Zhang, J.~Zhu, and J.~Chen, ``{SageAttention: Accurate 8-Bit Attention for Plug-and-Play Inference Acceleration},'' in \emph{International Conference on Learning Representations}, 2025.

\bibitem{lightvae}
S.~Gu, Y.~Yong, F.~Zhong, R.~Gong, C.~Lv, X.~Fan, L.~Yang, and X.~Liu, ``{LightVAE: Towards Compact and Efficient Video Autoencoders},'' \emph{arXiv preprint arXiv:2610.14726}, 2026.

\bibitem{gtasfm}
K.~Wang and S.~Shen, ``{Flow-Motion and Depth Network for Monocular Stereo and Beyond},'' \emph{IEEE Robotics and Automation Letters}, vol.~5, no.~2, pp. 3307--3314, 2020.

\bibitem{midair}
M.~Fonder and M.~Van~Droogenbroeck, ``{Mid-Air: A Multi-Modal Dataset for Extremely Low Altitude Drone Flights},'' in \emph{2019 IEEE/CVF Conference on Computer Vision and Pattern Recognition Workshops (CVPRW)}.\hskip 1em plus 0.5em minus 0.4em\relax IEEE, 2019, pp. 553--562.

\bibitem{mapfree}
E.~Arnold, J.~Wynn, S.~Vicente, G.~Garcia-Hernando, A.~Monszpart, V.~Prisacariu, D.~Turmukhambetov, and E.~Brachmann, ``{Map-Free Visual Relocalization: Metric Pose Relative to a Single Image},'' in \emph{European Conference on Computer Vision}.\hskip 1em plus 0.5em minus 0.4em\relax Springer, 2022, pp. 690--708.

\bibitem{scannet}
A.~Dai, A.~X. Chang, M.~Savva, M.~Halber, T.~Funkhouser, and M.~Nie{\ss}ner, ``{ScanNet: Richly-Annotated 3D Reconstructions of Indoor Scenes},'' in \emph{2017 IEEE Conference on Computer Vision and Pattern Recognition (CVPR)}.\hskip 1em plus 0.5em minus 0.4em\relax IEEE, 2017, pp. 2432--2443.

\bibitem{gauuscene}
B.~Xiong, N.~Zheng, J.~Liu, and Z.~Li, ``{GauU-Scene V2: Assessing the Reliability of Image-Based Metrics with Expansive Lidar Image Dataset Using 3DGS and NeRF},'' \emph{arXiv preprint arXiv:2404.04880}, 2024.

\bibitem{uco3d}
X.~Liu, P.~Tayal, J.~Wang, J.~Zarzar, T.~Monnier, K.~Tertikas, J.~Duan, A.~Toisoul, J.~Y. Zhang, N.~Neverova \emph{et~al.}, ``{UnCommon Objects in 3D},'' in \emph{2025 IEEE/CVF Conference on Computer Vision and Pattern Recognition (CVPR)}.\hskip 1em plus 0.5em minus 0.4em\relax IEEE, 2025, pp. 14\,102--14\,113.

\bibitem{depthmaster}
P.~Wang, S.~Wang, L.~Chen, Z.~Ma, G.~Zhang, and L.~Zhang, ``{DepthMaster: Unified Monocular Depth Estimation for Perspective and Panoramic Images},'' \emph{arXiv preprint arXiv:2606.12368}, 2026.

\bibitem{ntkrope}
{bloc97}, ``{NTK-Aware Scaled RoPE Allows LLaMA Models to Have Extended (8k+) Context Size Without Any Fine-Tuning and Minimal Perplexity Degradation},'' \url{https://www.reddit.com/r/LocalLLaMA/comments/14lz7j5/ntkaware_scaled_rope_allows_llama_models_to_have/}, 2023.

\bibitem{yarn}
B.~Peng, J.~Quesnelle, H.~Fan, and E.~Shippole, ``{YaRN: Efficient Context Window Extension of Large Language Models},'' in \emph{International Conference on Learning Representations}, vol. 2024, 2024, pp. 31\,932--31\,951.

\end{thebibliography}

\clearpage
\begingroup
\setcounter{section}{0}
\setcounter{figure}{0}
\setcounter{table}{0}
\setcounter{equation}{0}
\renewcommand{\thesection}{S\arabic{section}}
\renewcommand{\thesubsection}{\thesection.\arabic{subsection}}
\renewcommand{\thesubsectiondis}{\thesubsection.}
\renewcommand{\thefigure}{S\arabic{figure}}
\renewcommand{\thetable}{S\arabic{table}}
\renewcommand{\theequation}{S\arabic{equation}}
\renewcommand{\theHsection}{supp.\arabic{section}}
\renewcommand{\theHfigure}{supp.\arabic{figure}}
\renewcommand{\theHtable}{supp.\arabic{table}}
\renewcommand{\theHequation}{supp.\arabic{equation}}

\makeatletter
\twocolumn[{%
    \centering
    \normalfont\normalsize
    \vskip\IEEEtitletopspace\vskip\IEEEtitletopspaceextra\vskip0.2em
    {\huge \@title\par}
    \vspace{6pt}
    {\large\bfseries Supplemental Material\par}
    \vspace{8pt}
}]
\makeatother

This supplemental material provides additional data curation details (Sec.~\ref{app:data_curation}), autoregressive distillation (Sec.~\ref{app:ar_distillation}), panoramic \name (Sec.~\ref{app:panoramic}), and additional qualitative results (Sec.~\ref{app:additional_qualitative}).
We also provide \textcolor{cvprblue}{an~accompanying supplemental video and interactive demos} at \url{https://world-verse.github.io} to more vividly showcase \name's capabilities.

\section{Additional Data Curation Details}
\label{app:data_curation}

\subsection{Data Sources}
We combine self-collected Unreal Engine~5 (UE5) multi-trajectory panoramas with metric depth and posed views from public datasets.
For synthetic scenes, we use Aria Synthetic Environments~\cite{scenescript}, GTA-SfM~\cite{gtasfm}, MVS-Synth~\cite{deepmvs}, TartanAir~\cite{tartanair}, Mid-Air~\cite{midair}, and TartanGround~\cite{tartanground}.
For real-world scenes, we use DL3DV-10K~\cite{dl3dv}, Map-Free~\cite{mapfree}, ARKitScenes~\cite{arkitscenes}, ScanNet~\cite{scannet}, ScanNet++~\cite{scannet++}, and GauU-Scene~V2~\cite{gauuscene}.
For object-centric views, we use WildRGB-D~\cite{wildrgbd}, OmniObject3D~\cite{omniobject3d}, and uCO3D~\cite{uco3d}.
We construct the synchronized multi-view and hybrid layouts in Sec.~\ref{sec:training_multiview} using perspective views projected from our UE5 panoramas, stereo pairs from TartanAir~\cite{tartanair}, and six synchronized views from TartanGround~\cite{tartanground}.

\subsection{Sparse-View 3DGS Construction}
For large-scale UE5 panorama scenes, optimizing a single global 3DGS is computationally expensive and dilutes local geometric fidelity.
We therefore cluster nearby camera poses across multiple trajectories into local regions and reconstruct each region independently.
Within each region, following ArtiFixer~\cite{artifixer}, we partition cameras into two groups by pose, select sparse source views from one group, project the selected panoramas into perspective views, and optimize a local 3DGS using their RGB images and metric depth.
During training, reference views are sampled from these source views, and the local 3DGS is rendered at target cameras within and around the region to provide varying geometric coverage.
For smaller scenes and perspective public datasets, we apply the same pose-based source selection directly at the full-scene level.

\subsection{Degraded Dense-View 3DGS}
To complement sparse-view artifacts, we also construct full-sequence dense-view 3DGS reconstructions and apply post-reconstruction degradations on the fly during training.
Specifically, we adopt three degradations from ArtifactWorld~\cite{artifactworld}:
(i) surface cracks induced by shrinking Gaussian scales;
(ii) color outliers induced by adding Gaussian noise to the zeroth-order spherical-harmonic color coefficients of a random subset of Gaussians; and
(iii) local aliasing induced by replacing local RGB regions with upsampled low-resolution renderings.
Furthermore, we simulate local surface holes and depth-discontinuity gaps by finding contiguous Gaussian sets via spatial region growing or high depth-gradient boundaries, then either removing them or setting their colors to opaque black with equal probability.

\section{Autoregressive Distillation Details}
\label{app:ar_distillation}

\subsection{History Augmentation Schedule}
During windowed AR fine-tuning (Sec.~\ref{sec:distillation}), we retain the ground-truth latents of the initial chunk (Sink) and the preceding chunk (Tail) with probability $0.2$ for each window with history.
With the remaining probability $0.8$, Sink and Tail are perturbed with noise at level $\sigma \sim \mathcal{U}(0.5, 0.9)$ and reconstructed via one-step denoising generation in a single pass before serving as clean context.
During PDD few-step initialization, we apply the exact same retention probability and noise range, except that one-step history generation is performed by the frozen AR teacher rather than the evolving multi-head student, supplying identical context to both student and teacher.

\subsection{Rollout with Per-Chunk Random Exits}
During PDMD distribution matching, the student rolls out a trajectory chunk by chunk following Eq.~\eqref{eq:ar_window}, feeding previously generated chunks back as Sink and Tail.
Let $\sigma_0 > \cdots > \sigma_S = 0$ denote the $S$-step PDD noise grid ($S=4$ for our 4-step student).
For each chunk, we independently sample an exit-step index $n\in\{0,\ldots,S-1\}$ and denoise the chunk sequentially up to noise level $\sigma_n$, yielding noisy latent $\mathbf{z}$.
Whereas a standard single-velocity exit extrapolates the clean Target directly from $v_\theta(\mathbf{z},\sigma_n)$ via Eq.~\eqref{eq:flow_interpolant}, each PDD output head $v_{\theta,j}$ predicts the average velocity over interval $[\sigma_{j+1},\sigma_j]$, so we integrate the predictions over all remaining intervals in a single forward pass:
\begin{equation}
    \underbrace{\mathbf{z}-\sigma_n v_\theta(\mathbf{z},\sigma_n)}
        _{\text{single-velocity exit}}
    \;\longrightarrow\;
    \underbrace{\mathbf{z}+\sum_{j=n}^{S-1}
        (\sigma_{j+1}-\sigma_j)\,v_{\theta,j}(\mathbf{z},\sigma_n)}
        _{\text{PDD exit}} .
    \label{eq:ar_exit_estimate}
\end{equation}
Stopping at index $n$ uses $n+1$ function evaluations (NFEs); under uniform exit sampling, the expected cost per chunk is $\mathbb{E}[\mathrm{NFE}]=\tfrac{1}{S}\sum_{k=1}^{S} k = 2.5$ for $S=4$, reducing rollout overhead relative to full 4-step denoising.

\subsection{Bidirectional Scoring and Exit-Step Replay}
\begin{figure*}[!t]
    \centering
    \includegraphics[width=\textwidth]{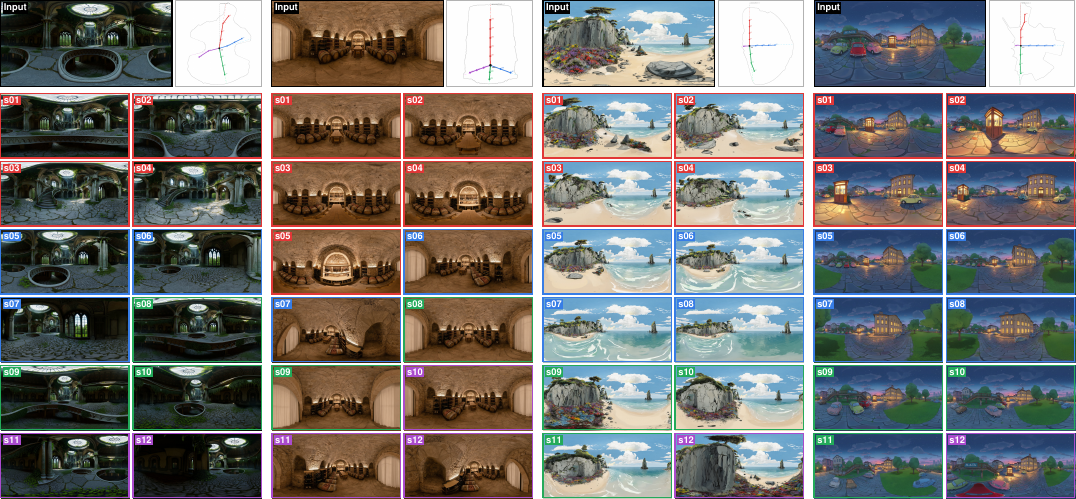}
    \vspace{-5mm}
    \caption{\textbf{Qualitative results of panoramic \name.}
    Each column shows one scene: the top row pairs the input panorama with its route map, and the remaining panels show the 12 target panoramas synthesized jointly in a single 13-view pass.
    Frame borders and slot tags (s01--s12) follow the route colors in the route map.
    Gray contours in the route maps visualize traversable boundaries derived from DepthMaster~\cite{depthmaster} depth, where surfaces with slopes above $25^\circ$ are treated as obstacles.}
    \label{fig:pano_qualitative}
    \vspace{-4mm}
\end{figure*}
Following PDMD~\cite{pdmd}, we initialize both the frozen real score network and the trainable fake score network from Stage~II bidirectional \name, alternating four fake-score updates with each student update (Sec.~\ref{sec:implementation}).
Using bidirectional score networks allows distribution matching to evaluate global consistency across the entire rolled-out sequence rather than within a single causal window.
All student rollouts run without gradient tracking to generate trajectories for fake-score training.
On the fourth fake-score update preceding each student update, we cache the rolled-out sequence together with each chunk's exit index and conditioning inputs.
In the subsequent student update, we re-noise the cached sequence and evaluate both score networks to obtain the projected distribution-matching update, then replay only each chunk's exit step with gradient tracking enabled on its cached inputs to compute the PDMD loss, avoiding backpropagation through full multi-step rollouts while keeping memory bounded.

\section{Details of Panoramic \name}
\label{app:panoramic}

\subsection{Panoramic Training Data}
\label{app:panoramic_data}
We train panoramic \name on the self-collected UE5 multi-trajectory panoramic videos with metric depth described in Sec.~\ref{app:data_curation}, represented in equirectangular projection (ERP) at a resolution of $2880\times1440$.
Sampling views along a single panoramic video only yields sequential layouts with limited viewpoint diversity.
We therefore exploit interleaved trajectories that traverse the same scene along different routes: we locate intersections where cameras from different trajectories pass close to each other, and jointly sample reference and target panoramas around these intersections across trajectories.
This intersection-based sampling preserves sufficient camera density around each sampled location while composing complex multi-view panoramic sequences that mix discrete views, continuous segments, and cross-route revisits.
We balance training samples across scenes and use only point clouds for rendering guidance.
We back-project reference panoramas using metric depth, convert the resulting points into Gaussians, and rasterize them at target camera poses following Sec.~\ref{sec:explicit_rendering_guidance}.
During training, these point clouds are back-projected using ground-truth depth rendered by UE5, whereas at inference we estimate panoramic depth from the reference panoramas with DepthMaster~\cite{depthmaster}.

\subsection{Training Setting of Panoramic \name}
\label{app:panoramic_training}
Panoramic \name shares \name's Wan2.1-I2V-14B~\cite{wan} backbone, control branch, and frame-wise latents, encoding each panorama as one latent frame.
RankRoPE ranks views by camera position alone and allocates the $P=22$ temporal rotary pairs with quotas $(8,6,8)$ to $(x,y,z)$, as described in Sec.~\ref{sec:panoramic}.

We adopt a progressive schedule that gradually increases spatial resolution.
As in Stage~I (Sec.~\ref{sec:training_multiview}), we retain the native frame indices while adapting the backbone to panoramas at $1408\times704$ with 21 views for $2{,}500$ iterations.
From iteration $2{,}500$ to $5{,}500$, we train at $1472\times736$ with 17 views and use the Stage~II cosine schedule in Eq.~\eqref{eq:annealing_schedule} (Sec.~\ref{sec:training_rankrope}) to transition from frame indices to camera position ranks along the temporal axis.
From iteration $5{,}500$ to $10{,}000$, we train at the full data resolution of $2880\times1440$ with 9 views per sample (one reference and eight targets).
Since the height and width token extents at this resolution exceed the pretrained positional range, we apply per-axis NTK-aware scaling~\cite{ntkrope,yarn} to the spatial RoPE axes while leaving the RankRoPE frequency spectrum on the temporal axis unchanged.

\begin{figure*}[!t]
    \centering
    \includegraphics[width=0.90\textwidth]{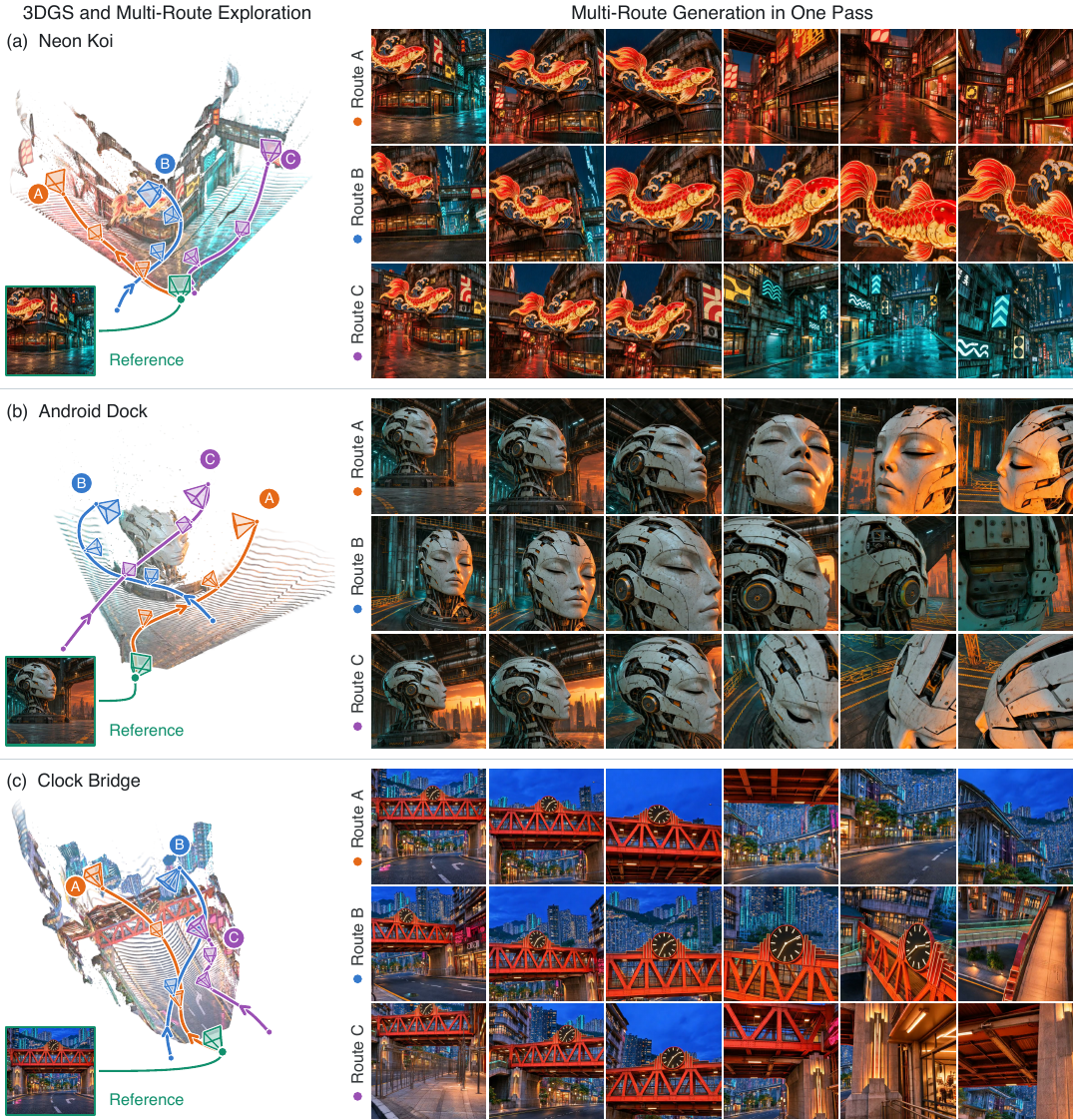}
    \vspace{-2mm}
    \caption{\textbf{Joint multi-route generation in one pass.}
    The left column shows the single reference image and its camera (green), the reconstructed 3DGS, and the three target routes.
    Each row on the right shows six generated views in order along the corresponding route, synthesized as 150 target views in one pass.}
    \label{fig:joint_multi_trajectory}
    \vspace{-3mm}
\end{figure*}
Finally, following the two-stage schedule in Sec.~\ref{sec:distillation}, we distill the high-resolution model into an 8-step sampler.
PDD~\cite{pdd} initialization runs for 500 iterations and distills a teacher CFG scale of $3.5$ into the multi-head student, after which PDMD~\cite{pdmd} refines the student for another 500 iterations with the same data, yielding 8-step denoising without CFG at inference.
Although training stops at 9 views per sample, panoramic \name generalizes to longer view sequences and handles 13-view inference with one input panorama and 12 target panoramas, as shown in Sec.~\ref{app:panoramic_qualitative}.

\subsection{Qualitative Results of Panoramic \name}
\label{app:panoramic_qualitative}

Fig.~\ref{fig:pano_qualitative} presents 13-view results of panoramic \name on four out-of-distribution panoramas spanning indoor and outdoor scenes with diverse visual styles.
For each input panorama, we estimate depth with DepthMaster~\cite{depthmaster} to extract the traversable region outlined by the gray contours in the route maps.
Within this region, an agent dynamically plans multiple routes radiating from the input camera, distributing the 12 target views across routes of varying lengths and directions to maximize view coverage of the scene.
Panoramic \name then synthesizes all target panoramas jointly in a single pass, guided by point-cloud renderings at the target cameras.
Across all four scenes, the generated panoramas remain consistent with the input and with each other along and across routes, while plausibly completing occluded or unobserved regions.

\section{Additional Qualitative Results}
\label{app:additional_qualitative}

\subsection{Joint Multi-Route Generation}
\label{app:joint_multi_trajectory}
\begin{figure*}[!t]
    \centering
    \includegraphics[width=\textwidth]{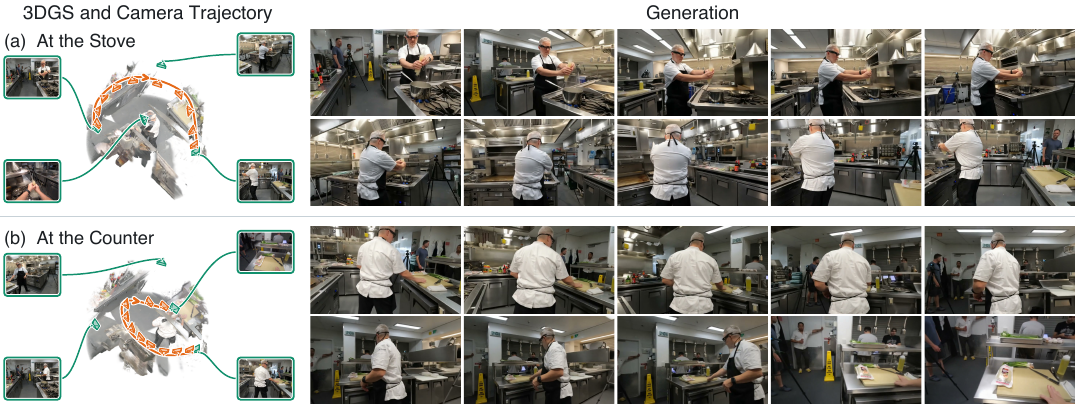}
    \vspace{-2mm}
    \caption{\textbf{Bullet-time synthesis from fixed views to arbitrary views at two timestamps.}
    Green lines connect each of the four fixed reference views to its camera pose, and orange cameras mark the ten sampled views shown on the right, ordered along the trajectory from left to right, top row first.}
    \label{fig:frozen_time}
    \vspace{-3mm}
\end{figure*}
Although each bidirectional training sample in Sec.~\ref{sec:implementation} contains at most 60 views (references and targets combined), \name extrapolates well beyond this training budget at inference.
For each scene in Fig.~\ref{fig:joint_multi_trajectory}, given a single reference image and its reconstructed 3DGS, we specify 50 target views along each of three diverging routes and jointly synthesize all 150 target views in a single bidirectional pass.
Across all three routes, \name maintains strong cross-route geometric and appearance consistency even for regions observed from markedly different angles: in Fig.~\ref{fig:joint_multi_trajectory}(a), the illuminated koi sign remains coherent across all three paths; in (b), Routes~B and~C reveal the same mechanical collar and side profile from distinct viewpoints; and in (c), the bridge and clock tower align seamlessly as Route~A passes beneath while Route~B rises toward the clock.

\subsection{Bullet-Time Synthesis: Fixed Views to Arbitrary Views}
\label{app:frozen_time}
To test whether \name supports bullet-time synthesis from fixed views to arbitrary views in real-world dynamic scenes, we reconstruct sparse-view 3DGS from four synchronized fixed cameras at two different timestamps of a multi-view kitchen recording.
Conditioned on these four references and their 3DGS renderings, \name synthesizes dense novel-view trajectories orbiting the chef at the stove and at the counter, as shown in Fig.~\ref{fig:frozen_time}.
Across wide viewpoint changes around the frozen instant, \name preserves the chef's pose, hand posture, and surrounding kitchen layout with high cross-view consistency.

\clearpage
\endgroup

\end{document}